\documentclass[a4paper]{article}
\usepackage{fullpage,natbib}
\usepackage[nopatch=eqnum]{microtype}
\usepackage[hyphens]{url}
\usepackage{graphicx,caption}
\usepackage{algorithm}
\usepackage{algpseudocode}
\usepackage{hyperref}
\newif\ifspacehack
\usepackage{paralist}
\usepackage{mathrsfs}
\usepackage{amssymb}
\usepackage{bm}
\usepackage{makecell}
\usepackage{tabulary}
\usepackage{xcolor}
\usepackage{prettyref}
\usepackage{mathtools}
\usepackage{amsmath}
\usepackage{amsthm}
\usepackage{mathtools}
\usepackage{footnote}
\usepackage{xspace}
\usepackage{multirow}
\usepackage{xcolor}
\usepackage{colortbl}
\usepackage{framed}
\usepackage{footnote}
\usepackage{nicefrac}
\usepackage{makecell}
\usepackage{amssymb}
\usepackage{bm}
\makesavenoteenv{tabular}
\makesavenoteenv{table}

\DeclareMathOperator{\Exp}{Exp}
\DeclareMathOperator{\Log}{Log}

\def \R {\mathbb{R}}

\newcommand{\Reg}{{\mathrm{Reg}}}

\newcommand{\halftick}{\ensuremath{\checkmark\kern-1.1ex\raisebox{.7ex}{\rotatebox[origin=c]{125}{--}}}}
\DeclareMathOperator*{\argmin}{argmin}

\newtheorem{lemma}{Lemma}
\newtheorem{assumption}{Assumption}

\newtheorem{remark}{Remark}

\usepackage{lipsum,booktabs}
\usepackage{amsmath,mathrsfs,amssymb,amsfonts,bm,enumitem}
\usepackage{rotating}
\usepackage{pdflscape}

\allowdisplaybreaks
\usepackage{appendix}
\usepackage{multirow,makecell}

\renewcommand{\hat}{\widehat}

\def \M {\mathcal{M}}

\def \O {\mathcal{O}}

\def \R {\mathbb{R}}

\def \X {\mathcal{X}}

\usepackage{mathtools}

\usepackage{graphicx,color} %

\definecolor{wine_red}{RGB}{228,48,64}
\definecolor{DSgray}{cmyk}{0,1,0,0}

\def \epsilon {\varepsilon}

\newcommand{\tref}[1]{Theorem~\ref{#1}}

\newcommand{\alref}[1]{Algorithm~\ref{#1}}

\usepackage{thmtools}
\usepackage{thm-restate} %

\usepackage{booktabs}
\algnewcommand{\algorithmicinitialization}{\textbf{Initialization:}}
\algnewcommand{\Initialization}{\item[\algorithmicinitialization]}
\title{Nearly Optimal Regret for Decentralized Online Riemannian Optimization}
\author{
    Ruixu Hu\\
    Southeast University\\
    \texttt{ruixu\_hu@seu.edu.cn}
    \and
    Hao Qiu\thanks{Corresponding authors.}\\
    National University of Singapore\\
    \texttt{hao.qiu@nus.edu.sg}
    \and
    Wenying Xu\footnotemark[1]\\
    Southeast University\\
    \texttt{wyxu@seu.edu.cn}
}
\date{}
\begin{document}
\maketitle
\begin{abstract}
Decentralized online Riemannian optimization on Hadamard manifolds arises in decentralized learning problems with intrinsically non-Euclidean decision spaces.  Existing first-order methods typically yield curvature-dependent regret bounds of order $\mathcal{O}(N^{5/4}\rho^{-1/2}\sqrt{\zeta T})$ for geodesically convex losses, where $N$ is the number of agents, $\rho$ denotes the spectral gap of the communication matrix,  $T$ is the time horizon, and $\zeta$ is a curvature-dependent factor. To overcome this limitation, we propose Decentralized Manifold Implicit Online Gradient Descent (DMI-OGD), a fully decentralized algorithm that combines an implicit proximal update  with weighted Fr\'echet mean consensus. For geodesically convex losses, DMI-OGD achieves a curvature-free regret bound of $\mathcal{O}(N^{5/4}\rho^{-1/2}\sqrt{T})$. For strongly geodesically convex losses, it achieves a regret bound of $\mathcal{O}(N^{3/2}\rho^{-1}\log T)$. To improve the network dependence, we introduce Accelerated Decentralized Manifold Follow-the-Regularized-Leader (ADM-FTRL). ADM-FTRL achieves regret bounds of $\mathcal{O}(N\rho^{-1/4}\sqrt{T\log N})$ for geodesically convex losses and $\mathcal{O}(N\rho^{-1/2}\log N\log T)$ for strongly geodesically convex losses, matching known Euclidean lower bounds up to logarithmic factors. Together, these results show that neither curvature dependence nor an additional polynomial dependence on the network parameters is intrinsic to decentralized online Riemannian optimization on Hadamard manifolds.
\end{abstract}

\section{Introduction}
\label{sec:introduction}
Decentralized optimization over Riemannian manifolds arises when multiple agents collaboratively learn decision variables with intrinsic non-Euclidean geometry \citep{sarlette2009consensus,sahinoglu2025decentralized}. Representative applications include decentralized principal component analysis \citep{Huang2020Communication,wang2024riemannian,wang2025riemannian2}, decentralized Gaussian mixture estimation on symmetric positive definite manifolds \citep{wang2025riemannian2}, and decentralized pose-graph optimization for multi-robot SLAM \citep{li2024distributed}. In these problems, each agent has access only to local data and communicates with its neighbors, while the decisions must respect the geometry of the underlying manifold. Moreover, in streaming and time-varying environments, data arrive sequentially and the local objectives may evolve over time \citep{yan2012distributed,hosseini2013online}. Instead of minimizing a fixed global objective, agents must make sequential decisions under changing losses and minimize regret with respect to the best decision in hindsight, motivating the study of \emph{decentralized online Riemannian optimization}. 

Recent work has begun to address decentralized online Riemannian optimization. \citet{chen2024decentralized} proposed decentralized projected Riemannian gradient methods for geodesically convex losses over Hadamard manifolds. These methods achieve a regret bound of order
$
\mathcal{O}\left(
N^{5/4}\rho^{-1/2}\sqrt{\zeta T}
\right),
$
where $N$ is the number of agents, $T$ is the time horizon, $\rho$ is the spectral gap of the communication matrix, and $\zeta$ denotes a curvature-dependent factor (formally defined in the next section). Recent centralized results have substantially clarified the role of
this curvature factor. In particular, \citet{rouximplicit} proposed an implicit optimistic online method, while \citet{fukushima2026towards} developed a Riemannian follow-the-regularized-leader (FTRL) method. Both approaches achieve curvature-free regret of order \(\mathcal{O}(\sqrt{T})\). These results demonstrate that curvature-dependent regret is a limitation
of particular update and feedback structures, rather than an intrinsic property of centralized Riemannian online optimization.

Beyond curvature dependence, decentralized online optimization introduces an additional challenge absent from centralized OCO: the communication network directly affects the regret.
\citet{wan2024nearly} achieved the nearly optimal regret bound $\mathcal{O}\left(N\rho^{-1/4}\sqrt{T\log N}\right)$ by exploiting accelerated gossip. Extending this network dependence to Riemannian manifolds is nontrivial even for standard consensus. Unlike Euclidean averaging, consensus over manifold-valued states cannot generally be implemented through linear combinations. Classical Riemannian consensus methods instead rely on intrinsic updates based on geodesic distances and Riemannian gradients, whose convergence analysis typically requires additional geometric arguments \citep{sarlette2009consensus,tron2012riemannian}. The difficulty is further amplified by accelerated gossip, which relies on signed linear combinations and extrapolation that are not intrinsically defined for manifold-valued states. Hence, it remains unclear whether curvature dependence and the additional network penalty can be eliminated simultaneously. These observations motivate the following question:

\begin{center}
\emph{Can decentralized online optimization over Hadamard manifolds achieve curvature-free regret with nearly optimal network dependence?}
\end{center}

\paragraph{Contributions.}
To address these gaps, we develop two decentralized online Riemannian algorithms. We first show that curvature-dependent regret is not intrinsic by introducing an implicit online gradient method. Building on this insight, we then propose an accelerated FTRL method that simultaneously removes curvature dependence and achieves nearly optimal dependence on the network. Our main contributions are summarized as follows.

\begin{itemize}
\item We propose \emph{Decentralized Manifold Implicit Online Gradient Descent}
(\textsc{DMI-OGD}). Unlike existing explicit Riemannian gradient methods, which linearize local losses and rely on curvature-dependent geometric comparisons, DMI-OGD formulates both the local update and the consensus step as intrinsic implicit minimization problems: each agent performs an implicit proximal update and aggregates the resulting points through a weighted Fr\'echet mean. The optimality condition of the proximal update and the intrinsic consensus operation avoid the curvature-dependent comparison inequalities required by explicit Riemannian methods. We prove regret bounds of $\mathcal{O}(N^{5/4}\rho^{-1/2}\sqrt{T})$ and $\mathcal{O}(N^{3/2}\rho^{-1}\log T)$ for geodesically convex and strongly geodesically convex losses, respectively. These results remove the curvature factor from existing decentralized Riemannian online optimization guarantees.

\item We further propose
\emph{Accelerated Decentralized Manifold Follow-the-Regularized-Leader}
(\textsc{ADM-FTRL}) to improve the network dependence while preserving the
curvature-free guarantee. The main challenge is that accelerated gossip cannot be directly applied to manifold points or to gradients lying in different tangent spaces. We overcome this difficulty through a block construction that performs accelerated gossip on cumulative local loss functions, which belong to a linear function space, and then maps the mixed losses back to the manifold using an FTRL update. The resulting algorithm achieves
$
    \mathcal{O}\!\left(
        N\rho^{-1/4}\sqrt{T\log N}
    \right)
$
regret for geodesically convex losses and
$
    \mathcal{O}\left(
        N\rho^{-1/2}\log N\log T
    \right)
$
for strongly geodesically convex losses. These bounds match the known Euclidean lower bounds in their polynomial dependence on \(N\), \(\rho\), and \(T\), up to logarithmic factors.

\end{itemize}

Together, these results show that neither a curvature-dependent factor nor an additional polynomial network penalty is intrinsic to decentralized online optimization.

\subsection{Related work}

\paragraph{Online Riemannian Optimization.}
Online convex optimization (OCO) provides a general framework for sequential decision-making under adversarially changing losses \citep{cesa2006prediction, hazan2016introduction, orabona2026}. In the context of Riemannian optimization \citep{absil2009optimization,zhang2016first}, extending OCO to manifold-valued decision spaces has recently attracted significant attention. \citet{wang2021no,wang2023online} established a systematic study of Riemannian online optimization over Hadamard manifolds by introducing Riemannian online gradient descent (R-OGD) under full-information feedback. For geodesically convex and strongly geodesically convex losses, R-OGD achieves regret bounds of $\mathcal{O}(\sqrt{\zeta T})$ and $\mathcal{O}(\zeta\log T)$, respectively, where $\zeta$ captures the distortion induced by the sectional curvature and the domain diameter. They also established a universal lower bound $\Omega(\sqrt{T})$, showing the optimal dependence on the horizon while leaving open whether the curvature-dependent factor is fundamental. 
Subsequent works have investigated ways to eliminate this geometric dependence. \citet{fukushima2026towards} showed that the $\sqrt{\zeta}$ dependence is intrinsic to R-OGD, while a Riemannian FTRL method can achieve curvature-independent $\mathcal{O}(\sqrt{T})$ regret under full-information feedback. Independently, \citet{rouximplicit} developed an implicit optimistic Riemannian online algorithm that matches Euclidean regret guarantees without dependence on curvature-related quantities. Under the stronger notion of horospherical convexity, \citet{sahinoglu2025curvature} showed that explicit Riemannian gradient
updates can also achieve curvature-independent regret bounds. Other extensions of online Riemannian optimization have considered zeroth-order feedback and tracking problems \citep{maass2022tracking}, dynamic and optimistic regret \citep{hu2023minimizing, wang2025riemannian}, and projection-free algorithms \citep{hu2023riemannian}. These developments demonstrate the growing interest in understanding how geometric structures influence online learning beyond Euclidean spaces.

\paragraph{Decentralized Online Optimization.}Decentralized online optimization in Euclidean spaces has been studied through decentralized online gradient methods and decentralized dual averaging approaches, combined with consensus-based communication protocols \citep{yan2012distributed,hosseini2013online}. These methods establish sublinear regret guarantees under local information exchange, with regret bounds of order $\mathcal{O}(N^{5/4}\rho^{-1/2}\sqrt{T})$ for convex losses and $\mathcal{O}(N^{3/2}\rho^{-1}\log T)$ for strongly convex losses, where $N$ denotes the number of agents and $\rho$ is the spectral gap of the communication matrix. Using accelerated gossip techniques, \citet{wan2024nearly,wan2025optimal} improved these bounds to $\widetilde{\mathcal{O}}(N\rho^{-1/4}\sqrt{T})$ and $\widetilde{\mathcal{O}}(N\rho^{-1/2}\log T)$, respectively. They further established matching lower bounds $\Omega(N\rho^{-1/4}\sqrt{T})$ and $\Omega(N\rho^{-1/2}\log T)$, showing optimal polynomial dependence on $N$, $\rho$, and $T$ up to logarithmic factors. The Riemannian counterpart has received considerably less attention. \citet{chen2024decentralized} initiated decentralized online optimization over Hadamard manifolds by proposing decentralized R-OGD and establishing the first dynamic regret guarantees for geodesically convex losses. In the stationary case, their analysis yields a curvature-dependent regret bound of order $\mathcal{O}(N^{5/4}\rho^{-1/2}\sqrt{\zeta T})$. More recently, \citet{sahinoglu2025decentralized} further investigated decentralized online optimization on Riemannian manifolds under more general settings. Nevertheless, whether curvature-independent regret and nearly optimal network dependence can be simultaneously achieved remains open.

\section{Preliminaries}
\paragraph{Geometry and Feasible Decisions.} 
Let $(\mathcal{M},g)$ be a finite-dimensional Riemannian manifold, where $g_x$ denotes the Riemannian metric on the tangent space $T_x\mathcal{M}$ at $x\in\mathcal{M}$. For any $u,v\in T_x\mathcal{M}$, we write $\langle u,v\rangle_x\triangleq g_x(u,v)$ for the induced inner product and $\|u\|_x\triangleq\sqrt{\langle u,u\rangle_x}$ for the corresponding norm. We denote by $d(\cdot,\cdot)$ the induced Riemannian distance, by $\Exp_x:T_x\mathcal{M}\to\mathcal{M}$ the exponential map, and by $\Log_x$ the logarithmic map whenever it is well-defined. When $\mathcal{M}$ is a Hadamard manifold, $\Exp_x$ is a global diffeomorphism and hence $\Log_x(y)$ is uniquely defined for every $x,y\in\mathcal{M}$. For a differentiable function $f:\mathcal{M}\to\mathbb{R}$, we denote its Riemannian gradient at $x$ by $\operatorname{grad}f(x)\in T_x\mathcal{M}$. The feasible decision set is denoted by $\mathcal{X}\subseteq\mathcal{M}$.

\paragraph{Decentralized Online Protocol.} Let $[m]\triangleq\{1,\ldots,m\}$ for any positive integer $m$. There are $N$ agents, represented by the vertex set $V=[N]$, that communicate over a fixed, undirected, and connected graph $G=(V,E)$. For each agent $i\in V$, its inclusive neighborhood is defined as
$\mathcal{N}(i)\triangleq \{j\in V:(i,j)\in E\}\cup\{i\}.
$ At each round \(t\in[T]\), every agent \(i\in[N]\) selects a decision
$x_{t, i}\in\X$. After making its decision, agent \(i\) observes its local
loss function \(f_{t,i}:\M\to\R\). The global loss function at round \(t\) is defined as $ f_t(x) \triangleq \sum_{i=1}^{N} f_{t,i}(x)$. 

After observing its local loss function, each agent may exchange information with its neighbors according to the gossip protocol specified below and then compute its next decision \(x_{t+1,i}\). Let $u^\star\in\argmin_{u\in\mathcal X}\sum_{t=1}^T f_t(u)$ be an optimal static comparator. The performance of agent $i\in V$ is measured by the regret
\[
    \Reg_{T} (i)\triangleq\sum_{t=1}^{T}f_t(x_{t,i}) -\sum_{t=1}^{T}f_t(u^\star).
\]
We also define $\Reg_T \triangleq \max_{i \in V} \Reg_{T} (i)$. In this paper, as in the previous work by \citet{wang2021no, chen2024decentralized}, we introduce the following assumptions:

\begin{assumption}[Manifold and domain]
\label{assum:domain}
The manifold $(\mathcal{M},g)$ is a Hadamard manifold. The feasible set $\mathcal{X}\subseteq\mathcal{M}$ is nonempty, closed, bounded, and geodesically convex, with diameter $D\triangleq\sup_{x,y\in\mathcal{X}}d(x,y)<\infty.$
\end{assumption}
\begin{assumption}[Geodesically convex losses]
\label{assum:convex-loss}
For every round \(t\in[T]\) and every agent \(i\in[N]\), the loss function
\(f_{t,i}:\mathcal{M}\to\mathbb{R}\) is geodesically convex on $\mathcal X$. Specifically,
for any \(x,y\in\mathcal{X}\), any \(s\in[0,1]\), and the unique geodesic
\(\gamma:[0,1]\to\mathcal{X}\) connecting \(x\) and \(y\),
\[
f_{t,i}(\gamma(s))
\leq
(1-s)f_{t,i}(x)
+
s f_{t,i}(y).
\]
\end{assumption}
\begin{assumption}[Lipschitz losses]\label{assum:lipschitz}
  For every round \(t\in[T]\) and every agent \(i\in[N]\), the loss function \(f_{t,i}\) is differentiable and \(L\)-Lipschitz on \(\mathcal{M}\), namely,
\[
\lvert f_{t,i}(x)-f_{t,i}(y)\rvert
\leq
L\,d(x,y),
\qquad
\forall x,y\in\mathcal{M}.
\]
\end{assumption}

A standard consequence of differentiability and $L$-Lipschitz continuity in Assumption~\ref{assum:lipschitz} is that $\|\operatorname{grad}f_{t,i}(x)\|_x\leq L$ for all $t\in[T]$, $i\in[N]$, and $x\in\mathcal{M}$.

For comparison with existing curvature-dependent regret bounds, whenever the sectional curvature of $\mathcal{M}$ admits a lower bound $\kappa\leq0$, we define, for any $r>0$, the curvature-dependent factor $\zeta(\kappa,r)$ by $\zeta(\kappa,r)\triangleq\sqrt{|\kappa|}r\coth\bigl(\sqrt{|\kappa|}r\bigr)$ if $\kappa<0$, and $\zeta(\kappa,r)\triangleq1$ if $\kappa=0$. In particular, $\zeta(\kappa,r)\geq1$ and $\zeta(\kappa,r)=\Theta\bigl(1+r\sqrt{|\kappa|}\bigr)$. When $r=D$, we simply write $\zeta\triangleq\zeta(\kappa,D)$. This quantity is introduced only to state and compare with existing curvature-dependent guarantees and is not required by our algorithms or analyses. 

\paragraph{Gossip Protocol.}
Following standard decentralized online optimization frameworks
\citep{yan2012distributed,hosseini2013online,wan2024nearly, chen2024decentralized,feng2026ido}, agents exchange
information via gossip. The protocol is characterized by a mixing matrix
$W\in\mathbb{R}^{N\times N}$, which is symmetric, positive semidefinite,
and doubly stochastic. Moreover,
$W_{ij}>0$ only if $i=j$ or $(i,j)\in E.$ Let $1=\sigma_1(W)\geq \sigma_2(W)\geq\cdots\geq\sigma_N(W)\geq0$ denote the  eigenvalues of $W$. We write $\sigma\triangleq\sigma_2(W)$ for the second-largest  eigenvalue of $W$ and define the spectral gap by $\rho\triangleq1-\sigma$. Throughout the paper, we consider mixing matrices satisfying $\sigma<1$, or equivalently, $\rho>0$.

Given local states $\{v_i\}_{i=1}^N$ belonging to a common real vector space,
the goal of gossip is to approximate their network average
$\bar{v}\triangleq\frac{1}{N}\sum_{i=1}^N v_i$ using only
neighbor-to-neighbor communication. Starting from
$v_i^{-1}=v_i^0=v_i$, agents perform $K$ gossip rounds according to
\begin{equation}
    v_i^{k+1}
    =(1+\theta)\sum_{j=1}^N W_{ij}v_j^k - \theta v_i^{k-1},~k=0,\ldots,K-1.
    \label{eq:accelerated-gossip}
\end{equation}
When $\theta=0$, this recurrence reduces to standard gossip
\citep{xiao2004fast}. For an appropriate choice of $\theta>0$, it corresponds
to accelerated gossip \citep{liu2011accelerated}. After $K$ rounds,
$v_i^K$ is used as agent $i$'s approximation of $\bar{v}$.

\section{Curvature-Free Decentralized Manifold Implicit OGD}
\label{sec:dogd}

In this section, we study decentralized online optimization over Hadamard manifolds and propose \emph{Decentralized Manifold Implicit Online Gradient Descent} (DMI-OGD). In contrast to explicit decentralized Riemannian gradient methods \citep{chen2024decentralized}, we establish regret bounds for both geodesically convex and strongly geodesically convex losses without the curvature-dependent factor $\zeta$.

Motivated by centralized implicit online methods \citep{campolongo2020temporal,fukushima2026towards,rouximplicit}, DMI-OGD employs implicit updates in both the local optimization and consensus aggregation stages, in the sense that both updates are defined through intrinsic minimization problems on the manifold. The complete procedure is presented in Algorithm~\ref{alg:miomd}. Unlike the decentralized Riemannian method of \citet{chen2024decentralized}, which linearizes each local loss using its Riemannian gradient, Step~\ref{ogd_update} directly minimizes the current loss regularized by the squared geodesic distance to the agent's current decision. Step~\ref{ogd_consensus} then computes the exact weighted Fr\'echet mean of the neighboring proximal points, rather than using an explicit Log--Exp consensus update. This fully implicit design avoids the curvature-dependent comparisons that introduce the factor $\zeta$. Each agent performs these computations locally and exchanges only manifold-valued proximal points with its neighbors.

\begin{algorithm}[h]
  \caption{Decentralized Manifold Implicit Online Gradient Descent (DMI-OGD)}
  \label{alg:miomd}
  \begin{algorithmic}[1]
    \Require Agent index $i$, feasible set $\X$, initial point $x_1\in\X$, positive step size sequence $\{\eta_t\}_{t=1}^T$, mixing matrix $W$
     \Initialization Set $x_{1,i}=x_1$
    \For{$t=1,\ldots,T$}
      \State Play $x_{t,i}$ and observe $f_{t,i}$
      \State Compute \[z_{t+1,i} = \argmin_{x\in\X}
      \{\eta_t f_{t,i} (x)+\tfrac{1}{2}d^2(x,x_{t,i})\}\] \label{ogd_update}
      \State Update \[x_{t+1,i}=\argmin_{x\in\X}
      \sum_{j \in \mathcal{N}(i)}W_{ij}d^2(x,z_{t+1,j})\] \label{ogd_consensus}
    \EndFor
  \end{algorithmic}
\end{algorithm}

\subsection{Geodesically Convex Losses}

We first establish the regret guarantee for geodesically convex losses.
\begin{restatable}{theorem}{thmogdconvex}
  \label{thm:dmi-ogd-convex}
  Suppose that Assumptions~\ref{assum:domain}, \ref{assum:convex-loss}, and~\ref{assum:lipschitz} hold. Each agent $i \in V$ runs Algorithm~\ref{alg:miomd} with $\eta_t=\frac{D\sqrt{\rho}}{L N^{1/4}\sqrt{t}}$. Then, the regret is bounded as
   \begin{equation}
    \Reg_T=\mathcal O(DL
      N^{5/4}\rho^{-1/2}\sqrt T).
    \label{eq:miomd-convex}
  \end{equation}
\end{restatable}
To the best of our knowledge, Theorem~\ref{thm:dmi-ogd-convex}
provides the first decentralized curvature-free regret guarantee under standard geodesically convex losses on Hadamard manifolds. The bound \(\mathcal{O}(DLN^{5/4}\rho^{-1/2}\sqrt{T})\) matches the classical Euclidean guarantees \citep{yan2012distributed,hosseini2013online} in its dependence on the number of agents \(N\), the spectral gap \(\rho\), and the time horizon \(T\), while avoiding the curvature-dependent factor $\zeta$ appearing in
existing decentralized Riemannian analyses.

\subsection{Strongly Geodesically
Convex Losses}

We next consider loss functions satisfying the following strong geodesic convexity condition.
\begin{assumption}[Strongly geodesically convex losses]
\label{assum:strong-loss}
For every round $t\in[T]$ and every agent $i\in[N]$, the loss function
$f_{t,i}:\mathcal{M}\to\mathbb{R}$ is $\mu$-strongly geodesically convex
on $\mathcal{X}$. Specifically, for any $x,y\in\mathcal{X}$, any
$s\in[0,1]$, and the unique geodesic $\gamma:[0,1]\to\mathcal{X}$
connecting $x$ and $y$,
\begin{align*}
f_{t,i}(\gamma(s))
\leq &
(1-s)f_{t,i}(x)
+s f_{t,i}(y) -\frac{\mu}{2}s(1-s)d^2(x,y).
\end{align*}
\end{assumption}

Under strongly geodesically convex losses, Algorithm~\ref{alg:miomd} retains the same two-stage update as in the geodesically convex setting. By adopting the decreasing step size $\eta_t={(\mu t)}^{-1},$ the algorithm exploits the strong geodesic convexity of the loss functions. The following theorem characterizes the regret guarantee of DMI-OGD under this step-size schedule.%

\begin{restatable}{theorem}{thmogdstrong}
  \label{thm:dmi-ogd-strong}
  Suppose that Assumptions~\ref{assum:domain}, \ref{assum:lipschitz}, and \ref{assum:strong-loss} hold. Each agent $i \in V$ runs Algorithm~\ref{alg:miomd} with $\eta_t=(\mu t)^{-1}$. Then, the regret is bounded as
   \begin{equation}
    \Reg_T =\O\left(\frac{L^2}{\mu}{N^{3/2}\rho^{-1}\log T}\right).
    \label{eq:miomd-strong}
  \end{equation}
\end{restatable}
 
Theorem~\ref{thm:dmi-ogd-strong} establishes the regret bound
$\mathcal{O}(\frac{L^2}{\mu}N^{3/2}\rho^{-1}\log T)$, improving the temporal dependence from \(\sqrt{T}\) to \(\log T\) and eliminating the explicit dependence on the domain diameter \(D\). Its
\(N^{3/2}\rho^{-1}\) dependence captures the cost of decentralized communication and matches that of decentralized online optimization with strongly convex losses in Euclidean spaces \citep{yan2012distributed}. Notably, this fast rate contains no curvature-dependent factor \(\zeta\), showing that the classical benefit of strong convexity is preserved on Hadamard manifolds under the fully implicit update.

\subsection{Proof Sketch of Theorems~\ref{thm:dmi-ogd-convex}
and~\ref{thm:dmi-ogd-strong}}
The complete proofs are deferred to the appendix. Let $\bar x_t$ be the Fr\'echet mean of $\{x_{t,j}\}_{j\in V}$ and define $S_t^2=\sum_{j=1}^N d^2(x_{t,j},\bar x_t)$. For any agent $i\in V$ and comparator $u\in\X$, adding and subtracting the losses evaluated at $\bar{x}_t$ and $x_{t,j}$, and applying Assumption~\ref{assum:lipschitz} yields
\begin{align*} 
\sum_{t=1}^{T}f_t(x_{t,i}) -\sum_{t=1}^{T}f_t(u)&\leq
\underbrace{\sum_{t=1}^T\sum_{j=1}^N
(f_{t,j}(x_{t,j})-f_{t,j}(u))}_{\mathsf{OPT}}+
\underbrace{L(N+\sqrt N)\sum_{t=1}^T S_t}_{\mathsf{NET}} .
\end{align*}
Here, $\mathsf{OPT}$ is the local online optimization term, whereas $\mathsf{NET}$ is the additional loss caused by network disagreement.
Bounding $\mathsf{OPT}$ relies on two ingredients. The first is a curvature-free estimate for the local implicit update.
\begin{restatable}[Implicit three-point inequality]{lemma}{lemthreepoint}
	\label{lem:implicit-three-point}
	Suppose that $f:\M\to\mathbb R$ is $\mu$-strongly geodesically convex on $\X$ for some $\mu\geq0$, where $\mu=0$ corresponds to geodesic convexity. For $p\in\X$ and $\eta>0$, let $q\in\argmin_{x\in\X}\{\eta f(x)+\frac12d^2(x,p)\}$. Then, for every $u\in\X$,
	\begin{equation*}
		\eta\bigl(f(q)-f(u)\bigr)\leq
		\frac12d^2(u,p)-\frac{1+\eta\mu}{2}d^2(u,q)-\frac12d^2(q,p).
	\end{equation*}
\end{restatable}
Applying Lemma~\ref{lem:implicit-three-point} to Step~3 of Algorithm~\ref{alg:miomd}, together with Assumption~\ref{assum:lipschitz} and the inequality $Lr-r^2/(2\eta_t)\leq\eta_tL^2/2$, bounds the local loss difference $f_{t,j}(x_{t,j})-f_{t,j}(u)$ by the comparator-distance change $\bigl[d^2(u,x_{t,j})-(1+\eta_t\mu)d^2(u,z_{t+1,j})\bigr]/(2\eta_t)$ and the residual term $\eta_tL^2/2$.

The remaining difficulty is that the proximal points $z_{t+1,j}$ are not the next-round decisions, so these distance terms do not telescope directly. The weighted Fr\'echet-mean update and the CAT(0) Jensen inequality imply
\begin{equation*}
\sum_{j=1}^N d^2(u,x_{t+1,j})\leq\sum_{j=1}^N d^2(u,z_{t+1,j}),
\end{equation*}
which restores telescoping after communication. Summing over agents and rounds and applying summation by parts therefore yield $\mathsf{OPT}\leq ND^2/(2\eta_T)+(NL^2/2)\sum_{t=1}^T\eta_t$ in the convex case.

To control $\mathsf{NET}$, we use the following disagreement estimate.

\begin{restatable}[Network disagreement]{lemma}{lemnetworkdisagreement}
\label{lem:network-disagreement}
Suppose Assumptions~\ref{assum:domain} and~\ref{assum:lipschitz} hold. Run Algorithm~\ref{alg:miomd} with an arbitrary positive step size sequence $\{\eta_t\}_{t=1}^T$. Then, for every $i\in[N]$ and $t\in[T]$, $d(x_{t,i},\bar x_t)\leq S_t\leq\sigma\sqrt N L\sum_{s=1}^{t-1}\sigma^{t-1-s}\eta_s$.
\end{restatable}

The proof combines the proximal displacement bound $d(z_{t+1,j},x_{t,j})\leq\eta_tL$ with the variance contraction of the exact weighted Fr\'echet mean update, yielding $S_{t+1}\leq\sigma S_t+\sigma\sqrt N L\eta_t$. Thus, the effect of each preceding local displacement is geometrically discounted by the mixing factor $\sigma$. Summing this recursion gives $\sum_{t=1}^T S_t\leq\frac{\sigma\sqrt N L}{1-\sigma}\sum_{t=1}^{T-1}\eta_t$, and hence $\mathsf{NET}\leq\frac{\sigma NL^2(\sqrt N+1)}{1-\sigma}\sum_{t=1}^{T-1}\eta_t$.

The exact weighted Fr\'echet mean is essential in both estimates: it preserves the comparator-distance potential used to control $\mathsf{OPT}$ and contracts the network variance used to control $\mathsf{NET}$. In contrast, closed-form Log--Exp consensus analyses generally require the curvature-dependent squared-distance comparison inequalities to establish these properties \citep{chen2024decentralized}.

Combining the bounds on $\mathsf{OPT}$ and $\mathsf{NET}$, using
$\rho=1-\sigma$, and substituting the step size in
Theorem~\ref{thm:dmi-ogd-convex} yield the convex result. For strongly geodesically convex losses, take $\eta_t=(\mu t)^{-1}$. The identity $(2\eta_t)^{-1}+\mu/2=(2\eta_{t+1})^{-1}$ makes the comparator-distance terms telescope exactly. Moreover, Assumptions~\ref{assum:lipschitz} and~\ref{assum:strong-loss} imply $d(x,y)\leq4L/\mu$ for all $x,y\in\X$, so the initial potential is $\O(NL^2/\mu)$. Together with $\sum_{t=1}^T\eta_t\leq(1+\log T)/\mu$, this gives $\mathsf{OPT}=\O(NL^2(1+\log T)/\mu)$. The preceding disagreement bound similarly gives $\mathsf{NET}=\O(N^{3/2}L^2(1+\log T)/(\mu\rho))$, which proves Theorem~\ref{thm:dmi-ogd-strong}.

\section{Accelerated Decentralized Manifold Follow-the-Regularized-Leader}

The previous section shows that curvature-dependent regret terms are not intrinsic to decentralized online optimization over Hadamard manifolds: DMI-OGD removes the factor $\zeta$ through intrinsic updates. However, its network dependence, $N^{5/4}\rho^{-1/2}$ for geodesically convex losses and $N^{3/2}\rho^{-1}$ for strongly geodesically convex losses, remains suboptimal. In this section, we further improve the network dependence while preserving the curvature-free guarantee.
Inspired by the block accelerated-gossip framework of \citet{wan2024nearly}, we propose \emph{Accelerated Decentralized Manifold Follow-the-Regularized-Leader} (ADM-FTRL). The main challenge is that Euclidean accelerated gossip in Equation~\eqref{eq:accelerated-gossip} relies on signed linear combinations of vector-valued states, which are not directly defined for manifold-valued decisions. Moreover, applying acceleration to Riemannian gradients evaluated at different decisions requires combining vectors from different tangent spaces and may introduce additional curvature-dependent distortions.

To overcome this difficulty, ADM-FTRL applies accelerated gossip to cumulative loss functions rather than manifold-valued decisions or tangent vectors. This choice enables accelerated gossip in the manifold setting because real-valued functions form a linear space in which the Chebyshev recurrence is well-defined. Each agent tracks a cumulative loss function through accelerated gossip and maps the resulting function state to a manifold-valued decision through an FTRL update.

\begin{algorithm}[h]
  \small
  \caption{Accelerated Decentralized Manifold Follow-the-Regularized-Leader (ADM-FTRL)}
  \label{alg:acftrl}
  \begin{algorithmic}[1]
    \Require Agent index $i$, feasible set $\mathcal{X}$, initial point $x_0\in\mathcal{X}$, horizon $T$, mixing matrix $W$, block length $B$ and gossip coefficient $\theta$ as specified in~\eqref{eq:block-length}, step size $\eta>0$, and regularizer $R_{x_0}(x)=d^2(x,x_0)/2$
    \Initialization Set $H_{1,i}=H_{2,i}\equiv0$ and $y_{1,i}=y_{2,i}=x_0$
    \For{$s=1,\ldots,Q$}
      \If{$2\le s<Q$}
        \State Set $k=0$ and $a_{s,i}^{-1}=a_{s,i}^{0}=H_{s,i}+\phi_{s-1,i}$
      \EndIf
      \For{$t\in \mathcal{I}_s$}
        \State Play $x_{t,i}=y_{s,i}$ and observe $f_{t,i}$
        \If{$2\le s<Q$}
          \State  Update
          \begin{equation}
              a_{s,i}^{k+1}=(1+\theta)\sum_{j \in \mathcal{N}(i)}W_{ij}a_{s,j}^k -\theta a_{s,i}^{k-1} \label{eq_alg_a}\end{equation}
          \State Set $k\gets k+1$
        \EndIf
      \EndFor
      \State Set $\phi_{s,i}$ according to Equation~\eqref{eq:block-loss}
      \If{$2\le s<Q$}
        \State Set $H_{s+1,i}=a_{s,i}^{B}$ and compute $y_{s+1,i}\in\argmin_{x\in\mathcal{X}} \{{\eta}H_{s+1,i}(x)+R_{x_0}(x)\}$
      \EndIf
    \EndFor
  \end{algorithmic}
\end{algorithm}

The algorithm operates in blocks of length $B$. Without loss of generality, we assume that $Q \triangleq T/B$ is an integer such that each block contains exactly $B$ time steps. Within each block, every agent keeps its decision fixed and performs one accelerated gossip iteration per round. Thus, the $B$ iterations required for an accelerated mixing phase are decentralized over the $B$ online rounds of the block, resulting in at most one neighbor-to-neighbor communication per round. The block length balances the accuracy of function tracking against the delay introduced by blockwise decision updates.

Let $c\triangleq1-1/\sqrt{2}$ and set
\begin{equation}
    B\triangleq\left\lceil\frac{\log(4\sqrt{14N})}{c\sqrt{\rho}}\right\rceil, \qquad \theta \triangleq \frac{1}{1+\sqrt{1-\sigma^2}}
    \label{eq:block-length}
\end{equation}
This choice provides sufficient contraction to keep the function-tracking error uniformly controlled across blocks and is independent of the horizon $T$. For every $s\in[Q]$, define the $s$-th block as $
    \mathcal I_s
    \triangleq
    \{(s-1)B+1,\ldots,sB\}.
$ Fix a common initial point $x_0\in\X$ and let $R_{x_0}:\X\to\mathbb R$ denote the regularizer used in the FTRL update. The local and network-averaged block losses are defined as
\begin{equation}
    \phi_{s,i}(x)
    \triangleq
    \sum_{t\in\mathcal I_s}f_{t,i}(x),
    \qquad
    \ell_s(x)
    \triangleq
    \frac{1}{N}\sum_{i=1}^N\phi_{s,i}(x).
    \label{eq:block-loss}
\end{equation}
Under Assumption~\ref{assum:lipschitz}, both $\phi_{s,i}$ and $\ell_s$
are differentiable and $BL$-Lipschitz on $\X$.

At the beginning of block $s$, $H_{s,i}$ represents agent $i$'s local estimate of the network-averaged cumulative loss from blocks $1,\ldots,s-2$, and the agent plays the fixed decision $y_{s,i}$ throughout
$\mathcal I_s$. For every $2\leq s\leq Q-1$, the preceding block loss $\phi_{s-1,i}$ is already available. Agent $i$ therefore initializes the accelerated gossip states as $a_{s,i}^{-1}=a_{s,i}^{0}=H_{s,i}+\phi_{s-1,i}$. The auxiliary functions $\{a_{s,i}^{k}\}_{k=-1}^{B}$ are the intermediate states of the accelerated gossip procedure, with one update performed during each round of block $s$.

At the end of block $s$, agent $i$ sets $H_{s+1,i}=a_{s,i}^{B}$ and computes the next block decision through the FTRL update $  y_{s+1,i}\in\argmin_{x\in\X}\left\{\eta H_{s+1,i}(x)+R_{x_0}(x)\right\}$ with the squared-distance regularizer $R_{x_0}(x)\triangleq\frac{1}{2}d^2(x,x_0)$. Because $\phi_{s,i}$ is formed only after block $s$ ends, it is mixed during block $s+1$ and first affects the decision $y_{s+2,i}$. Relative to a standard block FTRL update, this creates a one-block delay and explains the initialization $H_{1,i}=H_{2,i}\equiv0$ and $y_{1,i}=y_{2,i}=x_0$. Algorithm~\ref{alg:acftrl} gives the procedure in full.

\begin{remark}
The two proposed algorithms use at most one neighbor exchange per online round. Algorithm~\ref{alg:miomd} sends a proximal point $z_{t+1,i}$, and Algorithm~\ref{alg:acftrl} sends a function $a_{s,i}^{k}$ at each gossip iteration. The analysis assumes exact transmission of this function. For general losses, the size of its representation may grow with $T$. If the local losses admit the representation $f_{t,i}(x)=\sum_{r=1}^{p}\beta_{t,i,r}\psi_r(x)$ in a fixed basis known to all agents, then the block sums and gossip states lie in the same span, so $p$ coefficients suffice per message. For example, consider losses $f_{t,i}(X)=\operatorname{tr}(S_{t,i}X)-\log\det X$ on $d\times d$ symmetric positive definite matrices. DMI-OGD sends its proximal matrix, and ADM-FTRL need only send the symmetric coefficient matrix of the trace term in its gossip state. In either case, $d(d+1)/2$ scalars suffice per message.
\end{remark}
\begin{remark}
	Although Algorithm~\ref{alg:acftrl} is written in the standard FTRL form, our analysis only requires $y_{s,i}\in\mathcal{X}$ to satisfy the following constrained first-order condition for every $x\in\mathcal{X}$:
	\[
	\langle \operatorname{grad}H_{s,i}(y_{s,i})\!+\!\eta^{-1}\operatorname{grad}R_{x_0}(y_{s,i}),\! \Log_{y_{s,i}}(x) \rangle_{y_{s,i}}\!\ge\! 0.
	\]
	This relaxation is motivated by the observation that the network-averaged objective $\bar H_s+\eta^{-1}R_{x_0}$ remains strongly geodesically convex even when the signed gossip weights in~\eqref{eq_alg_a} render the local objective $H_{s,i}+\eta^{-1}R_{x_0}$ nonconvex. By keeping the local cumulative-loss gradients close to their network average, our blockwise gossip scheme ensures that every such $y_{s,i}$ stays close to the centralized minimizer $\widehat{x}_s$ (Lemma~\ref{lem:cftrl-decision-error}). The stated regret bounds therefore hold for any choice of constrained stationary point at each update.
\end{remark}

\subsection{Geodesically Convex Losses}
We first establish the regret guarantee of ADM-FTRL for geodesically
convex losses. Compared with DMI-OGD, which achieves an
$N^{5/4}\rho^{-1/2}$ dependence under the same curvature-free setting,
ADM-FTRL improves the network dependence by exploiting accelerated
function-state gossip. The key idea is that the accelerated mixing reduces
the function-tracking error within each block to a constant factor, allowing
the regret contribution from decentralized communication to match the
nearly optimal Euclidean dependence up to logarithmic factors.
\begin{restatable}{theorem}{thmftrlconvex}
  \label{thm:admi-ftrl-convex}
  Suppose that Assumptions~\ref{assum:domain}, \ref{assum:convex-loss}, and~\ref{assum:lipschitz} hold. Each agent $i \in V$ runs Algorithm~\ref{alg:acftrl} with $\eta={D}/({L\sqrt{B(T+B)}})$. Then, the regret is bounded as
  \begin{equation}
    \Reg_T=\O\left(
     {DLN\rho^{-1/4}\sqrt{T\log N}}\right).
    \label{eq:convex-main-new}
  \end{equation}
\end{restatable}
Theorem~\ref{thm:admi-ftrl-convex} shows that ADM-FTRL improves the
network dependence of DMI-OGD while preserving its curvature-free
guarantee. Specifically, it improves the dependence on the number of
agents from $N^{5/4}$ to $N$ and that on the spectral gap from
$\rho^{-1/2}$ to $\rho^{-1/4}$. Moreover, its regret bound, $\O\left(DLN\rho^{-1/4}\sqrt{T\log N}\right),$ matches the Euclidean lower bound $\Omega(N\rho^{-1/4}\sqrt{T})$ established by \citet{wan2024nearly} in terms of the polynomial dependence on $N$, $\rho$, and $T$, up to a $\sqrt{\log N}$ factor. Therefore, ADM-FTRL achieves nearly optimal network dependence on Hadamard manifolds without any dependence on the curvature-dependent factor $\zeta$.

\subsection{Strongly Geodesically Convex Losses}
We next consider strongly geodesically convex losses.
\begin{restatable}{theorem}{thmftrlstrong}
  \label{thm:admi-ftrl-strong}
  Suppose that Assumptions~\ref{assum:domain},~\ref{assum:lipschitz}, and \ref{assum:strong-loss} hold. Each agent $i \in V$ runs Algorithm~\ref{alg:acftrl} with $\eta=(B\mu)^{-1}$. Then, the regret is bounded as
   \begin{equation}
    \Reg_T
    =\O\left(\frac{L^2}{\mu}N\rho^{-1/2}\log N\log T\right).
    \label{eq:strong-main}
  \end{equation}
\end{restatable}
Theorem~\ref{thm:admi-ftrl-strong} demonstrates that ADM-FTRL can exploit strong geodesic convexity to achieve a logarithmic dependence on the horizon while maintaining the improved network dependence obtained from accelerated function tracking. Compared with DMI-OGD, the dependence on the number of
agents is reduced from $N^{3/2}$ to $N$, and the spectral-gap dependence is improved from $\rho^{-1}$ to $\rho^{-1/2}$. Moreover, the obtained regret bound $\O(\frac{L^2}{\mu}N\rho^{-1/2}\log N\log T)$ matches the Euclidean lower bound $\Omega(N\rho^{-1/2}\log T)$ established by \citet{wan2025optimal} in terms of the polynomial dependence on $N$, $\rho$, and $T$, up to logarithmic factors. Hence, ADM-FTRL achieves
nearly optimal network dependence on Hadamard manifolds while preserving
the logarithmic regret guarantee and avoiding any dependence on the
parameter $\zeta$.

\subsection{Proof Sketch of Theorems~\ref{thm:admi-ftrl-convex}
and~\ref{thm:admi-ftrl-strong}}

The complete proofs are deferred to the appendix. Let $Q=T/B$ and define the delayed centralized cumulative loss $\bar H_1=\bar H_2\equiv0$ and $\bar H_s=\sum_{\tau=1}^{s-2}\ell_\tau$ for $s\ge3$. For each block $s$, let $\hat x_s\triangleq\argmin_{x\in\X} \{\bar H_s(x)+\eta^{-1}R_{x_0}(x)\}$ denote the centralized delayed-FTRL decision.

Since Algorithm~\ref{alg:acftrl} keeps the decision fixed within each block, we have $x_{t,i}=y_{s,i}$ for $t\in\mathcal I_s$. Adding and subtracting $\ell_s(\hat x_s)$ gives, for every agent $i\in[N]$ and
comparator $u\in\X$,
\[
\begin{aligned}
&\sum_{t=1}^{T}f_t(x_{t,i})-\sum_{t=1}^{T}f_t(u) =
N\underbrace{\sum_{s=1}^{Q}
\bigl(\ell_s(\hat x_s)-\ell_s(u)\bigr)}_{\mathsf{OPT}}
+
N\underbrace{\sum_{s=1}^{Q}
\bigl(\ell_s(y_{s,i})-\ell_s(\hat x_s)\bigr)}_{\mathsf{TRACK}} .
\end{aligned}
\]
Here, $\mathsf{OPT}$ corresponds to the regret of an ideal centralized delayed-FTRL procedure, whereas $\mathsf{TRACK}$ measures the error caused by decentralized function tracking.

To control $\mathsf{TRACK}$, we first bound the error of function tracking. Unlike Euclidean accelerated gossip, the Chebyshev recurrence cannot be directly applied to manifold-valued decisions or Riemannian gradients, because signed linear combinations of manifold points are not intrinsically defined and gradients evaluated at different decisions belong to different tangent spaces. ADM-FTRL avoids this difficulty by applying accelerated gossip \eqref{eq_alg_a} to cumulative loss functions, which form a linear space.

The accelerated gossip contraction result in Proposition~1 of \citet{ye2023multi} can be applied pointwise to the function-valued states. Indeed, for any fixed $x\in\X$, the values
$\{H_{s,i}(x)\}_{i=1}^N$ belong to the same linear space and follow the same Chebyshev recurrence as the vector-valued states considered in \citet{ye2023multi}. Therefore, the accelerated recurrence preserves the average function $\frac1N\sum_{i=1}^N H_{s,i}=\bar H_s,$ and choosing $B=\mathcal O(\rho^{-1/2}\log N)$ guarantees the corresponding pointwise contraction. Moreover, the Riemannian gradient operator is linear with respect to the function argument. Therefore, the pointwise contraction is preserved after taking gradients, which yields the gradient approximation
\[
\max_{i\in[N]}\sup_{x\in\X}
\left\|
\operatorname{grad}H_{s,i}(x)
-\operatorname{grad}\bar H_s(x)
\right\|_x
\leq
\frac23BL .
\]

A remaining difficulty is that the signed coefficients introduced by the
Chebyshev recurrence may destroy the geodesic convexity of the local
function $H_{s,i}$. Nevertheless, the network average $\bar H_s$ remains a
valid centralized cumulative loss, and the regularized objective
$\bar H_s+\eta^{-1}R_{x_0}$ remains strongly geodesically convex. Instead of requiring local convexity, we analyze the distance between the decentralized decision \(y_{s,i}\) and the centralized delayed-FTRL solution $\hat{x}_s$. By combining the constrained first-order stationarity of the local update with the strong geodesic convexity of the centralized objective, we establish a local-to-central stability bound.

\begin{restatable}{lemma}{lemdecisionerror}
\label{lem:cftrl-decision-error}
Suppose Assumption~\ref{assum:lipschitz} holds. For any $s\in[Q]$, if $\bar H_s+\eta^{-1}R_{x_0}$ is $m$-strongly geodesically convex, then the
iterates generated by Algorithm~\ref{alg:acftrl} satisfy
$d(y_{s,i},\hat x_s)\leq\frac{4BL}{3m}.$
\end{restatable}

By Lemma~\ref{lem:cftrl-decision-error}, in the geodesically convex case,
the regularizer gives $m=\eta^{-1}$ and hence $d(y_{s,i},\hat x_s)\leq4\eta BL/3$. Since every block loss is $BL$-Lipschitz, the decision deviation directly translates into the tracking loss $\ell_s(y_{s,i})-\ell_s(\hat{x}_s) \leq BL d(y_{s,i},\hat{x}_s).$ Hence, this implies $\mathsf{TRACK}\leq\frac43\eta QB^2L^2$.

It remains to bound $\mathsf{OPT}$. We use the following centralized delayed-FTRL guarantee.

\begin{restatable}[Convex central delayed-FTRL regret]{lemma}{lemcentralftrlconvex}
\label{lem:cftrl-convex-central}
Suppose that $\ell_1,\ldots,\ell_Q$ are geodesically convex and $BL$-Lipschitz on $\X$. Then, for every $u\in\X$, it holds that
\[
\sum_{s=1}^{Q}
\bigl(\ell_s(\hat x_s)-\ell_s(u)\bigr)
\leq
\frac{D^2}{2\eta}
+\frac{5\eta}{2}QB^2L^2 .
\]
\end{restatable}

This lemma follows from the standard delayed-FTRL analysis. The be-the-leader argument controls the centralized leader sequence, while the one-block delay contributes the additional quadratic term. Combining this centralized bound with the tracking error gives
\[
\sum_{t=1}^{T}f_t(x_{t,i})-\sum_{t=1}^{T}f_t(u)
\leq
\frac{ND^2}{2\eta}
+\frac{23\eta}{6}NQB^2L^2 .
\]
Substituting $Q=T/B$, choosing $\eta=D/(L\sqrt{B(T+B)})$, and using $B=\mathcal O(\rho^{-1/2}\log N)$ proves Theorem~\ref{thm:admi-ftrl-convex}.

For strongly geodesically convex losses, every block loss is $B\mu$-strongly geodesically convex. With
$\eta=(B\mu)^{-1}$, the strong geodesic convexity modulus of the centralized regularized objective grows with the block index. Consequently, Lemma~\ref{lem:cftrl-decision-error} gives $d(y_{s,i},\hat x_s)\leq4L/[3(s-1)\mu]$, while the movement of consecutive centralized leaders decreases at the same harmonic rate. Summing these terms yields
\[
\sum_{t=1}^{T}f_t(x_{t,i})-\sum_{t=1}^{T}f_t(u)
\leq
\frac{NB\mu D^2}{2}
+\frac{16NBL^2}{3\mu}(1+\log Q).
\]
Finally, substituting $Q=T/B$ and $B=\mathcal O(\rho^{-1/2}\log N)$ yield Theorem~\ref{thm:admi-ftrl-strong}.

\section{Conclusion}
This paper studies decentralized online optimization over Hadamard manifolds and investigates whether curvature-dependent regret degradation is intrinsic to the decentralized setting. We propose DMI-OGD, which achieves regret bounds of $\O(DLN^{5/4}\rho^{-1/2}\sqrt{T})$ for geodesically convex losses and $\O((L^2/\mu)N^{3/2}\rho^{-1}\log T)$ for strongly geodesically convex losses, eliminating the dependence on the curvature-related factor $\zeta$. We further develop ADM-FTRL, which improves the network dependence and achieves regret bounds of $\O(DLN\rho^{-1/4}\sqrt{T\log N})$ and $\O((L^2/\mu)N\rho^{-1/2}\log N\log T)$, respectively. These results demonstrate that curvature-independent regret and nearly optimal polynomial network dependence can be obtained simultaneously under the considered manifold and communication models. Future work includes developing more computationally and communication-efficient algorithms, including approximate implicit updates and finite-dimensional communication schemes, and investigating whether fully explicit methods can retain curvature-independent regret guarantees under suitable geometric conditions.

\section*{Acknowledgments}
This work was supported in part by the National Natural Science Foundation of China under Grant 62573121; in part by the Basic Research Program of Jiangsu under Grant BK20250074; in part by the Scientific Research Innovation Capability Support Project for Young Faculty under Grant SRICSPYF-ZY2025167; in part by the Jiangsu Provincial Scientific Research Center of Applied Mathematics under Grant BK20233002; and in part by the SEU Innovation Capability Enhancement Plan for Doctoral Students under Grant CXJH\_SEU~26148. This work was also supported by the Singapore National Research Foundation under its AI Visiting Professorship Programme.
\bibliographystyle{abbrvnat}
\bibliography{ref}

@book{cesa2006prediction,
  title={Prediction, learning, and games},
  author={Cesa-Bianchi, Nicolo and Lugosi, G{\'a}bor},
  year={2006},
  publisher={Cambridge university press}
}

@article{wan2025optimal,
  title={Optimal and Efficient Algorithms for Decentralized Online Convex Optimization},
  author={Wan, Yuanyu and Wei, Tong and Xue, Bo and Song, Mingli and Zhang, Lijun},
  journal={Journal of Machine Learning Research},
  volume={26},
  number={135},
  pages={1--43},
  year={2025}
}

@article{xiao2004fast,
  title={Fast linear iterations for distributed averaging},
  author={Xiao, Lin and Boyd, Stephen},
  journal={Systems \& Control Letters},
  volume={53},
  number={1},
  pages={65--78},
  year={2004},
  publisher={Elsevier}
}

@misc{orabona2026,
      title={A Modern Introduction to Online Learning}, 
      author={Francesco Orabona},
      year={2026},
      eprint={1912.13213},
      archivePrefix={arXiv},
      primaryClass={cs.LG},
      url={https://arxiv.org/abs/1912.13213}, 
}

@article{hazan2016introduction,
  title={Introduction to online convex optimization},
  author={Hazan, Elad},
  journal={Foundations and Trends in Optimization},
  volume={2},
  number={3-4},
  pages={157--325},
  year={2016},
  publisher={Emerald Publishing Limited}
}

@article{ye2023multi,
  title={Multi-consensus decentralized accelerated gradient descent},
  author={Ye, Haishan and Luo, Luo and Zhou, Ziang and Zhang, Tong},
  journal={Journal of machine learning research},
  volume={24},
  number={306},
  pages={1--50},
  year={2023}
}

@inproceedings{wan2024nearly,
  title={Nearly optimal regret for decentralized online convex optimization},
  author={Wan, Yuanyu and Wei, Tong and Song, Mingli and Zhang, Lijun},
  booktitle={The Thirty Seventh Annual Conference on Learning Theory},
  pages={4862--4888},
  year={2024},
  organization={PMLR}
}

@article{liu2011accelerated,
  title={Accelerated linear iterations for distributed averaging},
  author={Liu, Ji and Morse, A Stephen},
  journal={Annual Reviews in Control},
  volume={35},
  number={2},
  pages={160--165},
  year={2011},
  publisher={Elsevier}
}

@inproceedings{zhang2016first,
  title={First-order methods for geodesically convex optimization},
  author={Zhang, Hongyi and Sra, Suvrit},
  booktitle={Conference on learning theory},
  pages={1617--1638},
  year={2016},
  organization={PMLR}
}

@book{absil2009optimization,
  title={Optimization Algorithms on Matrix Manifolds},
  author={Absil, P.-A. and Mahony, Robert and Sepulchre, Rodolphe},
  year={2009},
  publisher={Princeton University Press}
}

@article{yan2012distributed,
    title = {Distributed autonomous online learning: Regrets and intrinsic privacy-preserving properties},
    author = {Yan, Feng and Sundaram, Shreyas and Vishwanathan, SVN and Qi, Yuan},
    journal = {IEEE Transactions on Knowledge and Data Engineering},
    volume = {25},
    number = {11},
    pages = {2483--2493},
    year = {2013},
    publisher = {IEEE}
}

@inproceedings{hosseini2013online,
    title = {Online distributed optimization via dual averaging},
    author = {Hosseini, Saghar and Chapman, Airlie and Mesbahi, Mehran},
    booktitle = {52nd IEEE Conference on Decision and Control},
    pages = {1484--1489},
    year = {2013},
    organization = {IEEE}
}

@article{sahinoglu2025decentralized,
  title={Decentralized online Riemannian optimization beyond Hadamard manifolds},
  author={Sahinoglu, Emre and Shahrampour, Shahin},
  journal={arXiv preprint arXiv:2509.07779},
  year={2025}
}

@inproceedings{hu2023minimizing,
  title={Minimizing dynamic regret on geodesic metric spaces},
  author={Hu, Zihao and Wang, Guanghui and Abernethy, Jacob D},
  booktitle={The Thirty Sixth Annual Conference on Learning Theory},
  pages={4336--4383},
  year={2023},
  organization={PMLR}
}

@article{wang2021no,
  title={No-regret online learning over Riemannian manifolds},
  author={Wang, Xi and Tu, Zhipeng and Hong, Yiguang and Wu, Yingyi and Shi, Guodong},
  journal={Advances in Neural Information Processing Systems},
  volume={34},
  pages={28323--28335},
  year={2021}
}

@article{hu2023riemannian,
  title={Riemannian projection-free online learning},
  author={Hu, Zihao and Wang, Guanghui and Abernethy, Jacob D},
  journal={Advances in Neural Information Processing Systems},
  volume={36},
  pages={41980--42014},
  year={2023}
}

@article{wang2023online,
  title={Online optimization over Riemannian manifolds},
  author={Wang, Xi and Tu, Zhipeng and Hong, Yiguang and Wu, Yingyi and Shi, Guodong},
  journal={Journal of Machine Learning Research},
  volume={24},
  number={84},
  pages={1--67},
  year={2023}
}

@InProceedings{rouximplicit,
  title = 	 {Implicit {R}iemannian Optimism with Applications to Min-Max Problems},
  author =       {Roux, Christophe and Mart\'{\i}nez-Rubio, David and Pokutta, Sebastian},
  booktitle = 	 {Proceedings of the 42nd International Conference on Machine Learning},
  pages = 	 {52139--52172},
  year = 	 {2025},
  publisher =    {PMLR},
}

@article{chen2024decentralized,
  title={Decentralized online Riemannian optimization with dynamic environments},
  author={Chen, Hengchao and Sun, Qiang},
  journal={arXiv preprint arXiv:2410.05128},
  year={2024}
}

@article{wang2025riemannian,
  title={Riemannian online optimistic algorithms with dynamic regret},
  author={Wang, Xi and Yuan, Deming and Hong, Yiguang and Hu, Zihao and Wang, Lei and Shi, Guodong},
  journal={IEEE Transactions on Automatic Control},
  year={2025},
  publisher={IEEE}
}

@inproceedings{wang2025riemannian2,
  title={Riemannian Diffusion Adaptation for Distributed Optimization on Manifolds},
  author={Wang, Xiuheng and Borsoi, Ricardo Augusto and Richard, C{\'e}dric and Sayed, Ali H},
  booktitle={Forty-second International Conference on Machine Learning},
  year={2025}
}

@inproceedings{wang2024riemannian,
  title={Riemannian diffusion adaptation over graphs with application to online distributed PCA},
  author={Wang, Xiuheng and Borsoi, Ricardo Augusto and Richard, C{\'e}dric},
  booktitle={ICASSP 2024-2024 IEEE International Conference on Acoustics, Speech and Signal Processing (ICASSP)},
  pages={9736--9740},
  year={2024},
  organization={IEEE}
}

@inproceedings{
fukushima2026towards,
title={Towards Characterizing the Complexity of Riemannian Online Convex Optimization},
author={Hibiki Fukushima and Hiroshi Hirai and Shinji Ito},
booktitle={The 29th International Conference on Artificial Intelligence and Statistics},
year={2026},
url={https://openreview.net/forum?id=Rrbst1HHYL}
}

@book{sturm2003probability,
  author={Sturm, Karl-Theodor},
  title     = {Probability measures on metric spaces of nonpositive curvature},
  booktitle = {Heat Kernels and Analysis on Manifolds, Graphs, and Metric Spaces},
  pages     = {357--390},
  year      = {2003},
  publisher={SFB 611}
}

@article{campolongo2020temporal,
  title={Temporal variability in implicit online learning},
  author={Campolongo, Nicolo and Orabona, Francesco},
  journal={Advances in neural information processing systems},
  volume={33},
  pages={12377--12387},
  year={2020}
}

@ARTICLE{sahinoglu2025curvature,
  author={Sahinoglu, Emre and Shahrampour, Shahin},
  journal={IEEE Control Systems Letters}, 
  title={Online Optimization on Hadamard Manifolds: Curvature-Independent Regret Bounds on Horospherically Convex Objectives}, 
  year={2025},
  volume={9},
  number={},
  pages={2969-2974}}

@article{maass2022tracking,
  title={Tracking and regret bounds for online zeroth-order Euclidean and Riemannian optimization},
  author={Maass, Alejandro I and Manzie, Chris and Nesic, Dragan and Manton, Jonathan H and Shames, Iman},
  journal={SIAM Journal on Optimization},
  volume={32},
  number={2},
  pages={445--469},
  year={2022},
  publisher={SIAM}
}

@article{li2024distributed,
  title={Distributed pose-graph optimization with multi-level partitioning for multi-robot SLAM},
  author={Li, Cunhao and Guo, Guanghui and Yi, Peng and Hong, Yiguang},
  journal={IEEE Robotics and Automation Letters},
  volume={9},
  number={6},
  pages={4926--4933},
  year={2024},
  publisher={IEEE}
}

@InProceedings{Huang2020Communication,
  title = 	 {Communication-Efficient Distributed {PCA} by {R}iemannian Optimization},
  author =       {Huang, Long-Kai and Pan, Sinno},
  booktitle = 	 {Proceedings of the 37th International Conference on Machine Learning},
  pages = 	 {4465--4474},
  year = 	 {2020},
  editor = 	 {III, Hal Daumé and Singh, Aarti},
  volume = 	 {119},
  series = 	 {Proceedings of Machine Learning Research},
  month = 	 {13--18 Jul},
  publisher =    {PMLR}
}

@article{sarlette2009consensus,
  title={Consensus optimization on manifolds},
  author={Sarlette, Alain and Sepulchre, Rodolphe},
  journal={SIAM journal on Control and Optimization},
  volume={48},
  number={1},
  pages={56--76},
  year={2009},
  publisher={SIAM}
}

@article{tron2012riemannian,
  title={Riemannian consensus for manifolds with bounded curvature},
  author={Tron, Roberto and Afsari, Bijan and Vidal, Ren{\'e}},
  journal={IEEE Transactions on Automatic Control},
  volume={58},
  number={4},
  pages={921--934},
  year={2012},
  publisher={IEEE}
}

@article{feng2026ido,
  title={IDO-ADMM: Inexact Distributed Online Alternating Direction Method of Multipliers Under Full-Information and Bandit Feedback},
  author={Feng, Zhangcheng and Xu, Wenying and Cao, Jinde and Yang, Shaofu},
  journal={IEEE Transactions on Control of Network Systems},
  year={2026},
  publisher={IEEE}
}
\clearpage
\appendix
\section{Auxiliary results}
In this section, several auxiliary lemmas are presented that will be useful throughout the paper.
\subsection{Geometric properties on Hadamard manifolds}
The following lemma is a standard CAT(0) inequality on Hadamard manifolds, which characterizes the strong convexity property of squared distances.
\begin{restatable}[Corollary~2.5 in \citet{sturm2003probability}]{lemma}{lemsupcat}
\label{lem:sup-cat0}
Let $\gamma:[0,1]\to\M$ be the geodesic from $x$ to $y$.  For every
$a\in\M$ and $s\in[0,1]$,
\begin{equation}
  {d}^2(\gamma(s),a)
  \le(1-s){d}^2(x,a)+s{d}^2(y,a)
  -s(1-s){d}^2(x,y).
  \label{eq:sup-cat0}
\end{equation}
\end{restatable}

The next lemma provides a Jensen inequality for weighted Fr\'echet means, which is useful for analyzing the consensus step.

\begin{lemma}[Theorem~6.2 in \citet{sturm2003probability}]
\label{lem:Frechet-jensen}
Let \(y_1,\ldots,y_N\in\X\), and define $x_i=\arg\min_{x\in\X}\sum_{j=1}^{N}W_{ij}d^2(x,y_j),$ where \(W\) is a doubly stochastic mixing matrix. Then, for any geodesically convex function \(f:\X\rightarrow\mathbb{R}\), it holds that
\[
f(x_i)\leq \sum_{j=1}^{N}W_{ij}f(y_j),
\qquad i\in[N].
\]
\end{lemma}

The following variance contraction property quantifies the disagreement reduction induced by the weighted Fr\'echet mean consensus step.
\begin{restatable}[Lemma~3 in \citet{chen2024decentralized}]{lemma}{lemvariancecontraction}
  \label{lem:variance-contraction}
		For \(y_1,\ldots,y_N\in\X\), define $
		x_i=\argmin_{x\in\X}\sum_{j=1}^N W_{ij}{d}^2(x,y_j).$ Then it holds that $
		V_F(\{x_i\}_{i=1}^N)\le\sigma_2^2(W)V_F(\{y_i\}_{i=1}^N)$, where \(V_F\) denotes the Fréchet variance, defined for any \(p_1,\ldots,p_N\in\X\) by $V_F(\{p_i\}_{i=1}^N)\triangleq\min_{p\in\X}\frac1N\sum_{i=1}^N{d}^2(p,p_i)$.
\end{restatable}

    \subsection{Properties of Implicit Updates on Hadamard Manifolds}
The following two lemmas provide essential tools for analyzing the implicit proximal updates used in our algorithms. The first gives a generalized three-point inequality for implicit proximal updates under geodesic convexity and strong geodesic convexity. The second bounds the displacement of the proximal point from its reference point, which is used to control the update variation.
\lemthreepoint*

\begin{proof}
Define $\Phi(y)\triangleq\eta f(y)+\frac12d^2(y,p).$ By Lemma~\ref{lem:sup-cat0}, the function \(y\mapsto\frac12d^2(y,p)\) is \(1\)-strongly geodesically convex
on \(\X\). Since \(f\) is \(\mu\)-strongly geodesically convex,
\(\Phi\) is \((1+\eta\mu)\)-strongly geodesically convex.

Fix \(u\in\X\), and let \(\gamma:[0,1]\to\X\) be the unique
geodesic from \(q\) to \(u\), so that
\[
\gamma(0)=q,
\qquad
\gamma(1)=u.
\]
For every \(s\in(0,1]\), the strong geodesic convexity of \(\Phi\)
gives
\begin{align}
\Phi(\gamma(s))
\le\;&
(1-s)\Phi(q)+s\Phi(u)-\frac{1+\eta\mu}{2}
s(1-s)d^2(u,q).
\label{eq:prox-strong-convexity}
\end{align}
Since \(q\) minimizes \(\Phi\) over \(\X\), for every \(s\in[0,1]\), $\Phi(q)\le\Phi(\gamma(s)).$
Combining this inequality with
Equation~\eqref{eq:prox-strong-convexity}, we obtain
\begin{align*}
\Phi(q)
\le\;&
(1-s)\Phi(q)+s\Phi(u)-\frac{1+\eta\mu}{2}
s(1-s)d^2(u,q).
\end{align*}
Subtracting \((1-s)\Phi(q)\) from both sides and dividing by
\(s>0\) yields
\[
\Phi(q)
\le
\Phi(u)
-\frac{1+\eta\mu}{2}(1-s)d^2(u,q).
\]
Letting \(s\downarrow0\), we obtain
\[
\Phi(q)
+\frac{1+\eta\mu}{2}d^2(u,q)
\le
\Phi(u).
\]
Substituting the definition of \(\Phi\) gives
\[
\eta f(q)
+\frac12d^2(q,p)
+\frac{1+\eta\mu}{2}d^2(u,q)
\le
\eta f(u)+\frac12d^2(u,p).
\]
Rearranging proves the statement of Lemma~\ref{lem:implicit-three-point}.
\end{proof}

\begin{restatable}[Movement bound]{lemma}{lemmovement}
\label{lem:implicit-movement}
Suppose that \(f:\X\to\mathbb{R}\) is \(L\)-Lipschitz on \(\X\). For \(p\in\X\) and \(\eta>0\), let $q\in\argmin_{x\in\X}\{\eta f(x)+\frac12d^2(x,p)\}$.
Then, it holds that $d(q,p)\le\eta L.$
\end{restatable}
\begin{proof}
Let \(r\triangleq d(p,q)\). If \(r=0\), the result holds immediately. 
Suppose that \(r>0\), and let \(\gamma:[0,1]\to\X\) be the geodesic from \(q\) to \(p\) satisfying
\[
\gamma(0)=q,\qquad \gamma(1)=p,\qquad
d(\gamma(s),\gamma(s'))=|s-s'|r .
\]

For every \(s\in[0,1]\), it can be obtained from the optimality of $q$ that
\[
\eta f(q)+\frac12d^2(q,p)
\le
\eta f(\gamma(s))+\frac12d^2(\gamma(s),p).
\]
Therefore, the upper right derivative of the objective along \(\gamma\) at \(s=0\) is nonnegative, i.e.,
\begin{equation}
0\le
\eta\limsup_{s\downarrow0}
\frac{f(\gamma(s))-f(q)}{s}
+
\lim_{s\downarrow0}
\frac{\frac12d^2(\gamma(s),p)-\frac12d^2(q,p)}{s}.
\label{eq:movement-derivative-expansion}
\end{equation}

The first term in Equation~\eqref{eq:movement-derivative-expansion} can be bounded by the \(L\)-Lipschitz continuity of \(f\). Indeed, for any \(s>0\), we obtain
\[
f(\gamma(s))-f(q)
\le
|f(\gamma(s))-f(q)|
\le
Ld(\gamma(s),q)
=
Lsr,
\]
which implies
\begin{equation}
\limsup_{s\downarrow0}
\frac{f(\gamma(s))-f(q)}{s}
\le Lr .
\label{eq:movement-loss-derivative}
\end{equation}

For the second term, since \(\gamma\) is the geodesic from \(q\) to \(p\), we have
\(d(\gamma(s),p)=(1-s)r\). Hence, it holds that
\[
\frac12d^2(\gamma(s),p)
=
\frac12(1-s)^2r^2,
\]
and therefore
\begin{equation}
\lim_{s\downarrow0}
\frac{\frac12d^2(\gamma(s),p)-\frac12d^2(q,p)}{s}
=
-r^2 .
\label{eq:movement-distance-derivative}
\end{equation}

Combining Equations~\eqref{eq:movement-derivative-expansion},
\eqref{eq:movement-loss-derivative}, and
\eqref{eq:movement-distance-derivative}, we obtain
\[
0\le \eta Lr-r^2.
\]
Thus, we have $r^2\le\eta Lr.$ Since \(r>0\), dividing both sides by \(r\) gives
\(r\le\eta L\), which proves the lemma.
\end{proof}

\section{Omitted Details in Section~``Curvature-Free Decentralized Manifold Implicit OGD''}

In this section, we provide the omitted details for the proofs of Theorems~\ref{thm:dmi-ogd-convex} and~\ref{thm:dmi-ogd-strong}. 
We first establish a network disagreement bound for Algorithm~\ref{alg:miomd}, which quantifies the distance between each agent's decision \(x_{t,i}\) and the Fr\'echet mean \(\bar{x}_t\) of all agents' decisions. This bound is shared by the analyses of both geodesically convex and strongly geodesically convex losses. For completeness, we restate the lemma and provide its proof.
\lemnetworkdisagreement*
\begin{proof}
Recall that \(S_t\) denotes the network disagreement measure defined by $S_t=
(\sum_{i=1}^N d^2(x_{t,i},\bar{x}_t))^{1/2},$
where \(\bar{x}_t=\arg\min_{x\in\X}\sum_{i=1}^{N}d^2(x,x_{t,i})\) is the Fr\'echet mean of the agents' decisions at round \(t\).

Denote $\bar z_{t+1}\in\arg\min_{x\in\X}\sum_{j=1}^N d^2(x,z_{t+1,j}).$ Since \(\bar{x}_t\in\X\) is a feasible comparison point, the optimality of \(\bar z_{t+1}\) gives
\[
\sum_{j=1}^N d^2(z_{t+1,j},\bar z_{t+1})
\le
\sum_{j=1}^N d^2(z_{t+1,j},\bar{x}_t).
\]
Taking square roots and applying the triangle inequality together with Minkowski's inequality yields
\begin{align}
\left(\sum_{j=1}^N d^2(z_{t+1,j},\bar z_{t+1})\right)^{1/2}
&\le
\left(\sum_{j=1}^N d^2(z_{t+1,j},\bar x_t)\right)^{1/2}\le
\left(\sum_{j=1}^N d^2(z_{t+1,j},x_{t,j})\right)^{1/2}
+S_t .
\label{eq:pointwise-network-minkowski}
\end{align}

By Lemma~\ref{lem:implicit-movement}, each local implicit update in Algorithm~\ref{alg:miomd} satisfies $d(z_{t+1,j},x_{t,j})\le \eta_tL.$ Therefore, it follows that
\[
\left(\sum_{j=1}^N d^2(z_{t+1,j},x_{t,j})\right)^{1/2}
\le \eta_t\sqrt{N}L .
\]

Substituting this estimate into Equation~\eqref{eq:pointwise-network-minkowski} and applying the variance contraction in Lemma~\ref{lem:variance-contraction}, we have
\begin{align}
S_{t+1}
&=
\left(\sum_{i=1}^{N}d^2(x_{t+1,i},\bar{x}_{t+1})\right)^{1/2} \notag\\
&\leq
\sigma
\left(\sum_{j=1}^{N}d^2(z_{t+1,j},\bar z_{t+1})\right)^{1/2} \notag\\
&\leq
\sigma
\left(
\left(\sum_{j=1}^{N}d^2(z_{t+1,j},x_{t,j})\right)^{1/2}
+S_t
\right) \notag\\
&\leq
\sigma S_t+\sigma\eta_t\sqrt{N}L .\notag
\end{align}
Since all agents are initialized at the same point, \(S_1=0\). Iterating the above recursion gives
\[
S_t\le
\sigma\sqrt{N}L
\sum_{s=1}^{t-1}\sigma^{t-1-s}\eta_s .
\]
The same inequality holds for \(t=1\) under the empty-sum convention. Finally, by the definition of \(S_t\),
\[
d(x_{t,i},\bar{x}_t)\le S_t,
\qquad i\in[N],
\]
which completes the proof.
\end{proof}
\subsection{Omitted proof details for Theorem~\ref{thm:dmi-ogd-convex}}

In this section, we show the omitted details from Theorem~\ref{thm:dmi-ogd-convex}. To do so, we first introduce the following useful lemma that will
be crucial in the regret analysis of \alref{alg:miomd}.

\begin{restatable}[Convex local implicit regret]{lemma}{lemlocalimplicitregret}
	\label{lem:cvlocal_regret}
Under the same assumptions as Theorem~\ref{thm:dmi-ogd-convex}, Algorithm~\ref{alg:miomd} with a positive nonincreasing stepsize sequence \(\{\eta_t\}_{t=1}^T\) satisfies
			\[
			\sum_{t=1}^T\sum_{i=1}^N
			\bigl(f_{t,i}(x_{t,i})-f_{t,i}(u)\bigr)
			\le
			\frac{ND^2}{2\eta_T}
			+
			\frac{NL^2}{2}\sum_{t=1}^T\eta_t ,\quad\forall u\in\X.
			\]
\end{restatable}

   	\begin{proof}
    For any $u\in\X$, by adding and subtracting $f_{t,i}(z_{t+1,i})$, we obtain the decomposition
		\begin{equation}
			f_{t,i}(x_{t,i})-f_{t,i}(u)
			=
			f_{t,i}(z_{t+1,i})-f_{t,i}(u)
			+
			f_{t,i}(x_{t,i})-f_{t,i}(z_{t+1,i}).\label{eq_f_dec}
		\end{equation}
        According to the update rule in Step~\ref{ogd_update} of Algorithm~\ref{alg:miomd}, it follows from Assumption~\ref{assum:convex-loss} and Lemma~\ref{lem:implicit-three-point} that
		\[
		\eta_t\bigl(f_{t,i}(z_{t+1,i})-f_{t,i}(u)\bigr)
		\le
		\frac12{d}^2(u,x_{t,i})
		-\frac12{d}^2(u,z_{t+1,i})
		-\frac12{d}^2(z_{t+1,i},x_{t,i}).
		\]
		Dividing by \(\eta_t\) gives
		\begin{equation}
			f_{t,i}(z_{t+1,i})-f_{t,i}(u)
			\le
			\frac{{d}^2(u,x_{t,i})-{d}^2(u,z_{t+1,i})}{2\eta_t}
			-
			\frac{{d}^2(z_{t+1,i},x_{t,i})}{2\eta_t}.\label{eq_f_dec_term1}
		\end{equation}
		By Assumption~\ref{assum:lipschitz}, one can derive
		\begin{equation}
			f_{t,i}(x_{t,i})-f_{t,i}(z_{t+1,i})
			\le
			L{d}(x_{t,i},z_{t+1,i}).\label{eq_f_dec_term2}
		\end{equation}
		Combining Equation~\eqref{eq_f_dec}, Equation~\eqref{eq_f_dec_term1}, and Equation~\eqref{eq_f_dec_term2} yields
		\begin{align}
			f_{t,i}(x_{t,i})-f_{t,i}(u)
			&\le
			\frac{{d}^2(u,x_{t,i})-{d}^2(u,z_{t+1,i})}{2\eta_t}
			+L{d}(x_{t,i},z_{t+1,i})
			-\frac{{d}^2(x_{t,i},z_{t+1,i})}{2\eta_t}.\label{eq_fxu}
		\end{align}
		Moreover, we have
		\[
		L{d}(x_{t,i},z_{t+1,i})
		-\frac{{d}^2(x_{t,i},z_{t+1,i})}{2\eta_t}
		=
		-\frac1{2\eta_t}
		\bigl({d}(x_{t,i},z_{t+1,i})-\eta_tL\bigr)^2
		+\frac{\eta_tL^2}{2}
		\le
		\frac{\eta_tL^2}{2}.
		\]
		Substituting this inequality into Equation~\eqref{eq_fxu} yields
		
        	\begin{equation}
				f_{t,i}(x_{t,i})-f_{t,i}(u)
				\le
				\frac{{d}^2(u,x_{t,i})-{d}^2(u,z_{t+1,i})}{2\eta_t}
				+
				\frac{\eta_tL^2}{2}.\label{fitxu}
			\end{equation}
			Summing Equation~\eqref{fitxu} over \(i=1,\ldots,N\) gives
			\begin{align}
				&\sum_{i=1}^N
				\bigl(f_{t,i}(x_{t,i})-f_{t,i}(u)\bigr)\le
				\frac1{2\eta_t}
				\sum_{i=1}^N
				\bigl({d}^2(u,x_{t,i})-{d}^2(u,z_{t+1,i})\bigr)
				+
				\frac{N\eta_tL^2}{2}.
				\label{eq:convex-local-before-jensen}
			\end{align}
			For the weighted Fr\'echet mean update $
			x_{t+1,i}=  \argmin_{x\in\X} \sum_{j=1}^N W_{ij}{d}^2(x,z_{t+1,j})$, it follows from Lemma~\ref{lem:Frechet-jensen} that
			\begin{equation}
				{d}^2(u,x_{t+1,i})
				\le
				\sum_{j=1}^N W_{ij}{d}^2(u,z_{t+1,j}).\label{eq_jensen_d}
			\end{equation}
		Summing Equation~\eqref{eq_jensen_d} over \(i=1,\ldots,N\) and using
\(\sum_{i=1}^N W_{ij}=1\) for every \(j\in[N]\), we obtain
\begin{align}
\sum_{i=1}^N d^2(u,x_{t+1,i})
&\le \sum_{i=1}^N\sum_{j=1}^N W_{ij}d^2(u,z_{t+1,j}) \notag\\
&= \sum_{j=1}^N\left(\sum_{i=1}^N W_{ij}\right)d^2(u,z_{t+1,j}) \notag\\
&= \sum_{j=1}^N d^2(u,z_{t+1,j}).
\label{eq_dd}
\end{align}
			Multiplying by the negative number \(-(2\eta_t)^{-1}\), we have
			\begin{align}
			    -\frac1{2\eta_t}
			\sum_{i=1}^N {d}^2(u,z_{t+1,i})
			\le
			-\frac1{2\eta_t}
			\sum_{i=1}^N {d}^2(u,x_{t+1,i}).\label{eq_lemdd}
			\end{align}
			Define the potential $\Delta_t(u)\triangleq\sum_{i=1}^N{d}^2(u,x_{t,i}).$ Then, substituting Equation~\eqref{eq_lemdd} into Equation~\eqref{eq:convex-local-before-jensen} yields
			\begin{align}
				\sum_{i=1}^N
				\bigl(f_{t,i}(x_{t,i})-f_{t,i}(u)\bigr)
				\le
				\frac{\Delta_t(u)-\Delta_{t+1}(u)}{2\eta_t}
				+
				\frac{N\eta_tL^2}{2}.
				\label{eq:convex-local-one-round}
			\end{align}
			Summing over \(t=1,\ldots,T\), we get
			\begin{align}
				&\sum_{t=1}^T\sum_{i=1}^N
				\bigl(f_{t,i}(x_{t,i})-f_{t,i}(u)\bigr)\le
				\sum_{t=1}^T
				\frac{\Delta_t(u)-\Delta_{t+1}(u)}{2\eta_t}
				+
				\frac{NL^2}{2}\sum_{t=1}^T\eta_t .
				\label{eq:clocalsum}
			\end{align}
			Expanding the first sum in Equation~\eqref{eq:clocalsum} gives
			\begin{align}
				\sum_{t=1}^T
				\frac{\Delta_t(u)-\Delta_{t+1}(u)}{2\eta_t}
				&=
				\frac{\Delta_1(u)}{2\eta_1}
				+
				\sum_{t=2}^T
				\Delta_t(u)
				\left(
				\frac1{2\eta_t}-\frac1{2\eta_{t-1}}
				\right)
				-
				\frac{\Delta_{T+1}(u)}{2\eta_T}.
				\label{eq:cvtelescope}
			\end{align}
			Since \(\eta_t\) is nonincreasing, for any $t\ge 2$, the coefficients $
			\frac1{2\eta_t}-\frac1{2\eta_{t-1}}
			\ge 0$ are nonnegative.
			Moreover, since \(u,x_{t,i}\in\X\), $\Delta_t(u) =\sum_{i=1}^N{d}^2(u,x_{t,i}) \le ND^2$ holds.
			Dropping the final nonpositive term in Equation~\eqref{eq:cvtelescope} and using \(\Delta_t(u)\le ND^2\), we obtain
			\begin{align}
				\sum_{t=1}^T
				\frac{\Delta_t(u)-\Delta_{t+1}(u)}{2\eta_t}
				&\le
				\frac{ND^2}{2\eta_1}
				+
				ND^2
				\sum_{t=2}^T
				\left(
				\frac1{2\eta_t}-\frac1{2\eta_{t-1}}
				\right)
				\notag\\
				&=
				\frac{ND^2}{2\eta_1}
				+
				\frac{ND^2}{2}
				\left(
				\frac1{\eta_T}-\frac1{\eta_1}
				\right)
				\notag\\
				&=
				\frac{ND^2}{2\eta_T}.
				\label{eq:cvbound}
			\end{align}
			The proof can be completed by combining Equation~\eqref{eq:clocalsum} and Equation~\eqref{eq:cvbound}.
		
\end{proof}

For completeness, we restate \tref{thm:dmi-ogd-convex}, and provide its proof.
\thmogdconvex*
\begin{proof}
Fix an agent $i\in V$ and a comparator $u\in\X$. Recall $ \bar x_t=\argmin_{x\in\X}\sum_{j=1}^N d^2(x,x_{t,j})$. By adding and subtracting the losses evaluated at \(\bar x_t\) and
\(x_{t,j}\), we obtain
\begin{align}
f_t(x_{t,i})-f_t(u)&=
\sum_{j=1}^N
\bigl(f_{t,j}(x_{t,i})-f_{t,j}(\bar x_t)\bigr)+
\sum_{j=1}^N
\bigl(f_{t,j}(\bar x_t)-f_{t,j}(x_{t,j})\bigr)+\sum_{j=1}^N
\bigl(f_{t,j}(x_{t,j})-f_{t,j}(u)\bigr)\notag\\
&\le\sum_{j=1}^N\bigl(f_{t,j}(x_{t,j})-f_{t,j}(u)\bigr)
+NL d(x_{t,i},\bar x_t)+L\sum_{j=1}^N d(x_{t,j},\bar x_t).
\label{eq:individual-local-global}
\end{align}
where the inequality follows from Assumption~\ref{assum:lipschitz}.

Summing Equation~\eqref{eq:individual-local-global} over $t=1,\ldots,T$, we have 
\begin{align}
\sum_{t=1}^T\bigl(f_t(x_{t,i})-f_t(u)\bigr)
&\leq \sum_{t=1}^T \sum_{j=1}^N
\bigl(f_{t,j}(x_{t,j})-f_{t,j}(u)\bigr)
+
NL\sum_{t=1}^T d(x_{t,i},\bar x_t)
+L\sum_{t=1}^T\sum_{j=1}^N d(x_{t,j},\bar x_t) \notag
\\
&\le\sum_{t=1}^T \sum_{j=1}^N
\bigl(f_{t,j}(x_{t,j})-f_{t,j}(u)\bigr)
+L(N+\sqrt N)\sum_{t=1}^T S_t\label{eq_net_dec}\\
&\le\frac{ND^2}{2\eta_T}+\frac{NL^2}{2}\sum_{t=1}^T\eta_t +L(N+\sqrt N)\sum_{t=1}^T S_t,
\label{eq:individual-regret-before-network}
\end{align}
where the second inequality follows from the definition of \(S_t\) and the Cauchy--Schwarz inequality, which gives $\sum_{j=1}^{N}d(x_{t,j},\bar{x}_t)
\leq\sqrt{N}(\sum_{j=1}^{N}d^2(x_{t,j},\bar{x}_t))^{1/2} =\sqrt{N}S_t,$ together with \(d(x_{t,i},\bar{x}_t)\leq S_t\). The last inequality follows by applying Lemma~\ref{lem:cvlocal_regret} to the local implicit regret term.

Lemma~\ref{lem:network-disagreement} further yields
\begin{align}
\sum_{t=1}^T S_t
&\le
\sigma\sqrt{N}L
\sum_{t=2}^T
\sum_{s=1}^{t-1}
\sigma^{t-1-s}\eta_s
\notag\\
&=
\sigma\sqrt{N}L
\sum_{s=1}^{T-1}
\eta_s
\sum_{r=0}^{T-1-s}\sigma^r
\notag\\
&\le
\frac{\sigma\sqrt{N}L}{1-\sigma}
\sum_{s=1}^{T-1}\eta_s \notag \\
&\le
\frac{\sqrt{N}L}{\rho}
\sum_{s=1}^{T-1}\eta_s .
\label{eq:cumulative-network-disagreement}
\end{align}
Here, the second line follows by exchanging the order of summation and
setting \(r=t-1-s\), while the final two inequalities use
\(0\le \sigma<1\) and the definition \(\rho=1-\sigma\). Substituting Equation~\eqref{eq:cumulative-network-disagreement} into Equation~\eqref{eq:individual-regret-before-network}, and using $\sum_{t=1}^{T-1}\eta_t\le\sum_{t=1}^T\eta_t$, we have
\begin{equation}
\sum_{t=1}^T\bigl(f_t(x_{t,i})-f_t(u)\bigr)
\le \frac{ND^2}{2\eta_T}
+NL^2\left(\frac12+\frac{\sqrt N+1}{\rho}\right)\sum_{t=1}^T\eta_t.
\label{eq:individual-regret-before-stepsize}
\end{equation}
Choosing the stepsize sequence as
\[\eta_t=\frac{D\sqrt{\rho}}{L N^{1/4}\sqrt{t}},
\]
we have
\[
\eta_T=\frac{D\sqrt{\rho}}{L N^{1/4}\sqrt{T}},
\qquad\sum_{t=1}^T\eta_t
\le\frac{2D\sqrt{\rho T}}{L N^{1/4}}.
\]
Since \(N\ge1\) and \(0<\rho\le1\),
\[
\frac12+\frac{\sqrt N+1}{\rho}
=
\mathcal O\left(\frac{\sqrt N}{\rho}\right).
\]
Substituting the chosen learning rate into
Equation~\eqref{eq:individual-regret-before-stepsize} therefore gives
\[
\sum_{t=1}^T
\bigl(f_t(x_{t,i})-f_t(u)\bigr)
=
\mathcal O\left(
DLN^{5/4}\rho^{-1/2}\sqrt{T}
\right).
\]
Setting \(u=u^\star\) and maximizing over \(i\in V\) completes the
proof.
\end{proof}

\subsection{Omitted proof details for Theorem~\ref{thm:dmi-ogd-strong}}
The following lemma establishes the local regret bound of the implicit proximal updates under strongly geodesically convex losses, which will be used to derive the regret guarantee in Theorem~\ref{thm:dmi-ogd-strong}.
\begin{restatable}[Strongly convex local implicit regret]{lemma}{lemlocalimplicitregretsc}
	\label{lem:localsc}
Under the same assumptions as Theorem~\ref{thm:dmi-ogd-strong}, Algorithm~\ref{alg:miomd} with \(\eta_t=(\mu t)^{-1}\) satisfies
	\begin{equation*}
		\sum_{t=1}^T\sum_{i=1}^N\bigl(f_{t,i}(x_{t,i})-f_{t,i}(u)\bigr)\le\mathcal{O}\left( \frac{L^2}{\mu}N\log T\right) ,\quad\forall u\in\X.
		\end{equation*}
\end{restatable}

\begin{proof}
According to the update rule in Step 3 of Algorithm~\ref{alg:miomd}, it follows from Assumption~\ref{assum:strong-loss} and Lemma~\ref{lem:implicit-three-point} that
		\begin{equation*}
		\eta_t\bigl(f_{t,i}(z_{t+1,i})-f_{t,i}(u)\bigr)
		\le\frac12{d}^2(u,x_{t,i})-\frac{1+\eta_t\mu}{2}{d}^2(u,z_{t+1,i})-\frac12{d}^2(z_{t+1,i},x_{t,i}).
		\end{equation*}
		Dividing by \(\eta_t\) and separating the extra strong-convexity term, we obtain
		\begin{align}
			f_{t,i}(z_{t+1,i})-f_{t,i}(u)
			\le
			\frac{{d}^2(u,x_{t,i})-{d}^2(u,z_{t+1,i})}{2\eta_t}
			-\frac{\mu}{2}{d}^2(u,z_{t+1,i})-\frac{{d}^2(z_{t+1,i},x_{t,i})}{2\eta_t}.\label{eq_sf_dec_term1}
		\end{align}
		Combining Equation~\eqref{eq_f_dec}, Equation~\eqref{eq_sf_dec_term1}, and Equation~\eqref{eq_f_dec_term2} yields
		\begin{align}
			f_{t,i}(x_{t,i})-f_{t,i}(u)
			&\le
			\frac{{d}^2(u,x_{t,i})-{d}^2(u,z_{t+1,i})}{2\eta_t}
			-\frac{\mu}{2}{d}^2(u,z_{t+1,i})
			+Lr-\frac{r^2}{2\eta_t}\notag\\
			&\le
			\frac{{d}^2(u,x_{t,i})-{d}^2(u,z_{t+1,i})}{2\eta_t}
			-\frac{\mu}{2}{d}^2(u,z_{t+1,i})
			+\frac{\eta_tL^2}{2}\notag\\
            &=a_t d^2(u,x_{t,i})-\left(a_t+\frac{\mu}{2}\right)d^2(u,z_{t+1,i})+\frac{\eta_tL^2}{2},\label{eq:strong-local-one-agent-a}
		\end{align}
where $a_t=(2\eta_t)^{-1}=\mu t/2$. Since $\eta_t=(\mu t)^{-1}$, we have $a_t+\mu/2=\mu(t+1)/2=a_{t+1}$. Summing Equation~\eqref{eq:strong-local-one-agent-a} over $i$ and using Equation~\eqref{eq_dd} together with $a_{t+1}>0$, one can obtain
\begin{equation}
\sum_{i=1}^N\bigl(f_{t,i}(x_{t,i})-f_{t,i}(u)\bigr)
\le a_t\Delta_t(u)-a_{t+1}\Delta_{t+1}(u)+\frac{N\eta_tL^2}{2},
\label{eq:strong-local-one-round}
\end{equation}
where $\Delta_t(u)=\sum_{i=1}^N d^2(u,x_{t,i})$.
Summing Equation~\eqref{eq:strong-local-one-round} over $t=1,\ldots,T$ and telescoping the potential terms yield
\begin{align}
\sum_{t=1}^T\sum_{i=1}^N\bigl(f_{t,i}(x_{t,i})-f_{t,i}(u)\bigr)
&\le a_1\Delta_1(u)-a_{T+1}\Delta_{T+1}(u)+\frac{NL^2}{2}\sum_{t=1}^T\eta_t\notag\\
&\le a_1\Delta_1(u)+\frac{NL^2}{2}\sum_{t=1}^T\eta_t.
\label{eq:strong-local-telescope}
\end{align}

We next show that the initial potential $a_1\Delta_1(u)$ can be controlled solely in
terms of $L$ and $\mu$. Fix any $x,y\in\X$, and let
$\gamma:[0,1]\to\X$ be a constant-speed minimizing geodesic connecting
$x$ and $y$. By the $\mu$-strong geodesic convexity of $f_{t,i}$,
evaluated at $s=1/2$, we have
\begin{equation}
\frac{\mu}{8} d^2(x,y)
\le
\frac{f_{t,i}(x)+f_{t,i}(y)}{2}
-
f_{t,i}\bigl(\gamma(1/2)\bigr).
\label{eq:strong-midpoint-bound}
\end{equation}
On the other hand, the $L$-Lipschitz continuity of $f_{t,i}$ implies
\begin{align}
&\frac{f_{t,i}(x)+f_{t,i}(y)}{2}
-
f_{t,i}\bigl(\gamma(1/2)\bigr)
\notag\\
&\quad=
\frac{1}{2}
\left(
f_{t,i}(x)-f_{t,i}\bigl(\gamma(1/2)\bigr)
\right)
+
\frac{1}{2}
\left(
f_{t,i}(y)-f_{t,i}\bigl(\gamma(1/2)\bigr)
\right)
\notag\\
&\quad\le
\frac{L}{2}
\left(d\bigl(x,\gamma(1/2)\bigr)+
d\bigl(y,\gamma(1/2)\bigr)
\right)
\notag\\
&\quad=
\frac{L}{2}d(x,y),
\label{eq:lipschitz-midpoint-bound}
\end{align}
where the last equality follows because $\gamma$ is a constant-speed
minimizing geodesic.

Combining Equation~\eqref{eq:strong-midpoint-bound} and
Equation~\eqref{eq:lipschitz-midpoint-bound}, we obtain
\[
\frac{\mu}{8} d^2(x,y)
\le
\frac{L}{2} d(x,y).
\]
If $x=y$, the desired bound is trivially valid. Otherwise, dividing both
sides by $d(x,y)>0$ gives
\begin{equation}
d(x,y)
\le
\frac{4L}{\mu}.
\label{eq:strong-lipschitz-diameter}
\end{equation}

Since $a_1=\mu/2$, applying
Equation~\eqref{eq:strong-lipschitz-diameter} with $x=x_{1,i}$ and $y=u$ yields
\begin{align}
a_1\Delta_1(u)
&=
\frac{\mu}{2}
\sum_{i=1}^N d^2(u,x_{1,i})
\notag\\
&\le
\frac{\mu}{2}
N\left(\frac{4L}{\mu}\right)^2
=
\frac{8NL^2}{\mu}.
\label{eq:initial-potential-bound}
\end{align}
Moreover,
\begin{equation}
\sum_{t=1}^T\eta_t
=
\frac{1}{\mu}\sum_{t=1}^T\frac{1}{t}
\le
\frac{1+\log T}{\mu}.
\end{equation}
Substituting these bounds into
Equation~\eqref{eq:strong-local-telescope}, we obtain
\begin{align}
\sum_{t=1}^T\sum_{i=1}^N
\bigl(f_{t,i}(x_{t,i})-f_{t,i}(u)\bigr)
&\le
\frac{8NL^2}{\mu}
+
\frac{NL^2}{2\mu}(1+\log T)=
\frac{L^2}{2\mu}N(17+\log T).
\end{align}
For \(T\ge2\), \(17+\log T=\mathcal{O}(\log T)\), and hence
\[
\sum_{t=1}^T\sum_{i=1}^N
\bigl(f_{t,i}(x_{t,i})-f_{t,i}(u)\bigr)
=
\mathcal{O}\left(
\frac{L^2}{\mu}N\log T
\right).
\]
This completes the proof.
\end{proof}

For completeness, we restate Theorem~\ref{thm:dmi-ogd-strong} and provide its proof.
\thmogdstrong*
\begin{proof}
The regret decomposition established in Equation~\eqref{eq_net_dec} of the proof of Theorem~\ref{thm:dmi-ogd-convex} remains valid under strongly geodesically convex losses. Therefore, for any agent \(i\in V\) and comparator \(u\in\X\), it suffices to bound the local implicit regret term and the network disagreement term separately.

For the strongly geodesically convex stepsizes $\eta_t=(\mu t)^{-1},$ Equation~\eqref{eq:cumulative-network-disagreement} gives
\[
\sum_{t=1}^T S_t\le\frac{\sqrt{N}L}{\rho}\sum_{t=1}^{T-1}\eta_t\le\frac{\sqrt{N}L}{\mu\rho}(1+\log T).
\]
For \(T\ge2\), this implies
\[\sum_{t=1}^T S_t=\mathcal O\left(\frac{\sqrt{N}L}{\mu\rho}\log T\right).
\]

On the other hand, Lemma~\ref{lem:localsc} bounds the local implicit regret term as
\[
\sum_{t=1}^T\sum_{j=1}^N\bigl(f_{t,j}(x_{t,j})-f_{t,j}(u)\bigr)
=\mathcal O\left(\frac{NL^2}{\mu}\log T\right).
\]

Combining the above two bounds with Equation~\eqref{eq_net_dec}, we obtain, for every agent \(i\in V\),
\begin{align}
\sum_{t=1}^T
\bigl(f_t(x_{t,i})-f_t(u)\bigr)
&=
\mathcal O\left(
\frac{NL^2}{\mu}\log T+L(N+\sqrt{N})\frac{\sqrt{N}L}{\mu\rho}\log T\right)
\notag\\
&=\mathcal O\left(
\frac{NL^2}{\mu}\left(1+\frac{\sqrt{N}+1}{\rho}\right)\log T\right).\notag
\end{align}
Since \(0<\rho\le1\) and \(N\ge1\), we have
\[
1+\frac{\sqrt{N}+1}{\rho}=\mathcal O\left(\frac{\sqrt{N}}{\rho}\right).
\]
Therefore,
\[
\sum_{t=1}^T\bigl(f_t(x_{t,i})-f_t(u)\bigr)=\mathcal O\left(\frac{L^2}{\mu}
N^{3/2}\rho^{-1}\log T\right).
\]
Finally, setting \(u=u^\star\) and taking the maximum over \(i\in V\) completes the proof.
\end{proof}

\section{Omitted Details in Section~``Accelerated Decentralized Manifold Follow-the-Regularized-Leader''}
In this section, we provide the omitted details for the proofs of Theorems~\ref{thm:admi-ftrl-convex} and~\ref{thm:admi-ftrl-strong}. Both proofs compare the decentralized FTRL decisions generated by Algorithm~\ref{alg:acftrl} with an ideal centralized delayed-FTRL sequence. We first establish a function-tracking estimate shared by the two settings and then treat the geodesically convex and strongly geodesically convex regret analyses separately.

Recall that \(Q=T/B\). Because the block loss \(\phi_{s-1,i}\) is mixed during block \(s\) and first affects the
decision in block \(s+1\), the decision played in block \(s\) can depend on the network-averaged losses only through block \(s-2\). Accordingly, define the centralized cumulative loss available with one-block delay by
\begin{equation}
    \bar H_1 \equiv \bar H_2 \equiv 0,
    \qquad
    \bar H_s \coloneqq \sum_{\tau=1}^{s-2}\ell_\tau,
    \quad s=3,\ldots,Q.\label{eq:cftrl-central-history}
\end{equation}
Thus, \(\bar H_s\) is the exact cumulative loss available to an ideal centralized learner subject to the same one-block delay as Algorithm~2, and \(H_{s,i}\) is agent \(i\)'s local approximation of
this function. Although the local functions \(H_{s,i}\) need not coincide with \(\bar H_s\), the accelerated gossip recurrence acts linearly on the communicated function states and preserves their network average. Hence, \(\bar H_s\) is the natural contraction target of the communication process. To quantify the resulting tracking error, we first recall the following accelerated-gossip lemma, which gives the exact average-preservation property and geometric contraction of the stacked state vector.

\begin{restatable}[Proposition 1 in \citet{ye2023multi}]{lemma}{lemchebcontraction}
 	\label{lem:nmiomd-cheb-contraction}
	Let $v^{k+1}=(1+\theta)Wv^k-\theta v^{k-1}$ and $\theta=\left(1+\sqrt{1-\sigma_2^2(W)}\right)^{-1}$
		with \(v^{-1}=v^0\in\R^N\). Let $
		\bar v=\frac1N\mathbf 1\mathbf 1^\top v^0.$ Then, for every integer \(K\ge1\),
		\begin{equation}
\frac{1}{N}\mathbf{1}^\top v^K=\frac{1}{N}\mathbf{1}^\top v^0,
\qquad
\|v^K-\bar v\|_2\le \sqrt{14}\left(1-\left(1-\frac{1}{\sqrt{2}}\right)\sqrt{\rho}\right)^K\,\|v^0-\bar v\|_2.
\end{equation}
\end{restatable}
Lemma~\ref{lem:nmiomd-cheb-contraction} shows that accelerated gossip
preserves the initial network average exactly, while contracting the
disagreement from this average geometrically after \(K\) communication
rounds. In particular, with \(K=B\), the choice of the block length in
Equation~\eqref{eq:block-length} provides the contraction needed to
control the function-tracking error and the corresponding gradient
approximation uniformly across blocks.

Using Lemma~\ref{lem:nmiomd-cheb-contraction}, the next lemma translates this function-tracking estimate into a stability bound for the FTRL update. Specifically, we compare the local decision \(y_{s,i}\) generated by Algorithm~\ref{alg:acftrl} with the centralized delayed-FTRL decision $\hat{x}_s=  \argmin_{x\in\X} \left\{\bar H_s(x)+\eta^{-1}R_{x_0}(x) \right\}.$ Because accelerated gossip introduces signed combinations of loss functions, the local objectives need not remain geodesically convex. Consequently, the proof does not rely on the global optimality of \(y_{s,i}\). Instead, it combines the constrained first-order stationarity condition of the local update with the strong geodesic convexity and global optimality of the centralized regularized objective. For completeness, we restate Lemma~\ref{lem:cftrl-decision-error} and provide its proof.
\lemdecisionerror*
\begin{proof}
We first establish a uniform bound on the gradient-tracking error
between the local cumulative loss \(H_{s,i}\) and the delayed
centralized cumulative loss \(\bar H_s\), which is then used to compare
\(y_{s,i}\) with \(\hat x_s\). The initialization gives $H_{1,i}=H_{2,i}\equiv0$ and $\bar H_1=\bar H_2\equiv0$. Suppose that $\frac1N\sum_{i=1}^N H_{s,i}=\bar H_s$ for some $s\in\{2,\ldots,Q-1\}$. For any $x\in\M$, the average-preservation property in Lemma~\ref{lem:nmiomd-cheb-contraction} gives
\begin{align*}
\frac1N\sum_{i=1}^N H_{s+1,i}(x)
&=\frac1N\sum_{i=1}^N a_{s,i}^B(x)
=\frac1N\sum_{i=1}^N a_{s,i}^0(x)\\
&=\frac1N\sum_{i=1}^N\bigl(H_{s,i}(x)+\phi_{s-1,i}(x)\bigr)
=\bar H_s(x)+\ell_{s-1}(x)
=\bar H_{s+1}(x).
\end{align*}
Since $x$ is arbitrary, induction yields
\begin{equation}
\frac1N\sum_{i=1}^N H_{s,i}=\bar H_s,
\qquad s\in[Q].\label{eq_HHbar}
\end{equation}
Fix $s\in\{2,\ldots,Q-1\}$ and $x\in\X$. Differentiating the Chebyshev recursion \eqref{eq_alg_a} at $x$ gives
\begin{equation*}
\operatorname{grad}a_{s,i}^{k+1}(x)
=(1+\theta)\sum_{j=1}^N W_{ij}\operatorname{grad}a_{s,j}^k(x)
-\theta\operatorname{grad}a_{s,i}^{k-1}(x),
\end{equation*}
where $\operatorname{grad}a_{s,i}^{-1}(x)
=\operatorname{grad}a_{s,i}^0(x)
=\operatorname{grad}H_{s,i}(x)+\operatorname{grad}\phi_{s-1,i}(x).$
The average identity \eqref{eq_HHbar} implies
\begin{equation*}
\frac1N\sum_{i=1}^N\operatorname{grad}a_{s,i}^0(x)
=\operatorname{grad}\bar H_s(x)+\operatorname{grad}\ell_{s-1}(x)
=\operatorname{grad}\bar H_{s+1}(x).
\end{equation*}

All these gradients belong to the common tangent space \(T_x\M\). Let \(\{e_r\}_{r=1}^{\dim(\M)}\) be an orthonormal basis of \(T_x\M\). For each
\(r\in[\dim(\M)]\), define $g_{s,r}^k(x)\coloneqq
\bigl(
\langle\operatorname{grad}a_{s,1}^k(x),e_r\rangle_x,\ldots,
\langle\operatorname{grad}a_{s,N}^k(x),e_r\rangle_x
\bigr)^\top\in\R^N.$ The gradient recursion and the preceding average identity imply
\[
g_{s,r}^{k+1}(x)=(1+\theta)Wg_{s,r}^k(x)-\theta g_{s,r}^{k-1}(x),
\qquad
g_{s,r}^{-1}(x)=g_{s,r}^0(x),
\]
and
\[
\frac1N\mathbf1^\top g_{s,r}^0(x)
=
\left\langle\operatorname{grad}\bar H_{s+1}(x),e_r\right\rangle_x.
\]
Therefore, applying Lemma~\ref{lem:nmiomd-cheb-contraction} with \(K=B\)
gives
\[
\left\|g_{s,r}^B(x)
-\left\langle\operatorname{grad}\bar H_{s+1}(x),e_r\right\rangle_x
\mathbf1\right\|_2
\le
\sqrt{14}(1-c\sqrt{\rho})^B
\left\|g_{s,r}^0(x)
-\left\langle\operatorname{grad}\bar H_{s+1}(x),e_r\right\rangle_x
\mathbf1\right\|_2.
\]
Squaring the above inequality, summing over \(r\in[\dim_{\M}]\), and using
Parseval's identity yield
\begin{align*}
&\sum_{i=1}^N
\left\|
\operatorname{grad}H_{s+1,i}(x)
-\operatorname{grad}\bar H_{s+1}(x)
\right\|_x^2\\
&\le
14(1-c\sqrt{\rho})^{2B}
\sum_{i=1}^N
\left\|
\operatorname{grad}H_{s,i}(x)-\operatorname{grad}\bar H_s(x)
+\operatorname{grad}\phi_{s-1,i}(x)
-\operatorname{grad}\ell_{s-1}(x)
\right\|_x^2,
\end{align*}
where we used \(H_{s+1,i}=a_{s,i}^B\) and
\[
\operatorname{grad}a_{s,i}^0(x)-\operatorname{grad}\bar H_{s+1}(x)
=
\operatorname{grad}H_{s,i}(x)-\operatorname{grad}\bar H_s(x)
+\operatorname{grad}\phi_{s-1,i}(x)
-\operatorname{grad}\ell_{s-1}(x).
\]
Taking square roots and using
\((1-c\sqrt{\rho})^B\le\exp(-cB\sqrt{\rho})\), we obtain
\begin{align*}
&\left(\sum_{i=1}^N
\left\|
\operatorname{grad}H_{s+1,i}(x)
-\operatorname{grad}\bar H_{s+1}(x)
\right\|_x^2\right)^{1/2}\\
&\le
\sqrt{14}\exp(-cB\sqrt{\rho})
\left(\sum_{i=1}^N
\left\|
\operatorname{grad}H_{s,i}(x)-\operatorname{grad}\bar H_s(x)
+\operatorname{grad}\phi_{s-1,i}(x)
-\operatorname{grad}\ell_{s-1}(x)
\right\|_x^2\right)^{1/2}.
\end{align*}

Since each block contains $B$ losses, using Assumption~\ref{assum:lipschitz} yields
\begin{equation*}
\|\operatorname{grad}\phi_{s-1,i}(x)\|_x\le BL,
\qquad
\|\operatorname{grad}\ell_{s-1}(x)\|_x\le BL.
\end{equation*}
Let $E_s\triangleq
\max_{i\in[N]}\sup_{x\in\X}
\|\operatorname{grad}H_{s,i}(x)-\operatorname{grad}\bar H_s(x)\|_x.$ The preceding estimates and the triangle inequality imply
\begin{equation*}
E_{s+1}
\le
\sqrt{14N}\exp(-cB\sqrt\rho)(E_s+2BL)
\le\frac14(E_s+2BL),
\end{equation*}
where the last inequality follows from the choice of $B$ in Equation~\eqref{eq:block-length}. Since $E_1=E_2=0$, induction gives
\begin{equation}
E_s\le\frac23BL,
\qquad s\in[Q].
\label{eq:cftrl-gradient-error-intermediate}
\end{equation}

For \(s=1,2\), the initialization and \(\bar H_1=\bar H_2\equiv0\) give $y_{s,i}=\hat x_s=x_0,$ so the claimed bound holds immediately. Now fix \(s\in\{3,\ldots,Q\}\) and \(i\in[N]\). By the update rule in Algorithm~\ref{alg:acftrl}, \(y_{s,i}\) satisfies the constrained
first-order condition
\begin{equation*}
\left\langle
\operatorname{grad}H_{s,i}(y_{s,i})
+\frac1\eta\operatorname{grad}R_{x_0}(y_{s,i}),
\Log_{y_{s,i}}(\hat x_s)
\right\rangle_{y_{s,i}}
\ge0.
\end{equation*}
On the other hand, the $m$-strong geodesic convexity of $\bar H_s+\eta^{-1}R_{x_0}$ and the optimality of $\hat x_s$ imply
\begin{align*}
0
&\ge\left\langle\operatorname{grad}\bar H_s(y_{s,i})+\frac1\eta\operatorname{grad}R_{x_0}(y_{s,i}),
\Log_{y_{s,i}}(\hat x_s)
\right\rangle_{y_{s,i}}
+\frac m2d^2(y_{s,i},\hat x_s)\\
&\ge-\|\operatorname{grad}\bar H_s(y_{s,i})-\operatorname{grad}H_{s,i}(y_{s,i})\|_{y_{s,i}}
d(y_{s,i},\hat x_s)+\frac m2d^2(y_{s,i},\hat x_s),
\end{align*}
where the last inequality follows from the preceding stationarity condition and the Cauchy--Schwarz inequality. Applying Equation~\eqref{eq:cftrl-gradient-error-intermediate} gives
\begin{equation*}
0\ge-\frac23BL\,d(y_{s,i},\hat x_s)+\frac m2d^2(y_{s,i},\hat x_s).
\end{equation*}
If $y_{s,i}=\hat x_s$, the result is immediate. Otherwise, dividing by $\frac m2d(y_{s,i},\hat x_s)$ yields
\begin{equation*}
d(y_{s,i},\hat x_s)\le\frac{4BL}{3m}.
\end{equation*}
\end{proof}

\subsection{Omitted proof details for Theorem~\ref{thm:admi-ftrl-convex}}
To control the centralized optimization term under geodesically convex
losses, we first analyze the delayed-FTRL sequence $\hat{x}_s
\in \argmin_{x\in\X}\left\{\bar H_s(x)+\eta^{-1}R_{x_0}(x)\right\}.$ Because \(\bar H_s\) contains the block losses only up to block \(s-2\), this sequence incurs a one-block delay relative to the standard FTRL leader sequence. The following lemma bounds the regret of this delayed sequence by combining a be-the-leader argument with a stability estimate for consecutive centralized FTRL iterates.

\lemcentralftrlconvex*

\begin{proof}
Define the standard centralized FTRL decisions
\[
z_s
\triangleq
\argmin_{x\in\X}
\left\{
\sum_{\tau=1}^{s-1}\ell_\tau(x)
+\frac1\eta R_{x_0}(x)
\right\},
\qquad s=1,\ldots,Q+1.
\]
Since the sum is empty for $s=1$, we have $z_1=x_0$. Moreover, the definition of $\bar H_s$ in Equation~\eqref{eq:cftrl-central-history} gives
\[
\hat x_1=z_1,
\qquad
\hat x_s=z_{s-1},
\quad s=2,\ldots,Q.
\]

For $s=0,\ldots,Q$, define
\[
F_s(x)
\triangleq
\sum_{\tau=1}^{s}\ell_\tau(x)
+\frac1\eta R_{x_0}(x),
\]
where the sum is empty when $s=0$. Thus, $z_s$ minimizes $F_{s-1}$ and $z_{s+1}$ minimizes $F_s$. Since each $\ell_\tau$ is geodesically convex and $R_{x_0}$ is $1$-strongly geodesically convex, $F_{s-1}$ is $\eta^{-1}$-strongly geodesically convex. The quadratic growth inequality at its minimizer $z_s$ therefore gives
\[
F_{s-1}(z_{s+1})
\ge
F_{s-1}(z_s)
+\frac1{2\eta}d^2(z_s,z_{s+1}).
\]
Using $\ell_s(z_{s+1})=F_s(z_{s+1})-F_{s-1}(z_{s+1}),$ we obtain
\[
\ell_s(z_{s+1})
+\frac1{2\eta}d^2(z_s,z_{s+1})
\le
F_s(z_{s+1})-F_{s-1}(z_s).
\]
Summing this inequality over $s=1,\ldots,Q$ telescopes the right-hand side and yields
\begin{align}
\sum_{s=1}^Q\ell_s(z_{s+1})
+\frac1{2\eta}\sum_{s=1}^Q d^2(z_s,z_{s+1})
&\le
\sum_{s=1}^Q
\bigl(F_s(z_{s+1})-F_{s-1}(z_s)\bigr)\notag\\
&=
F_Q(z_{Q+1})-F_0(z_1)
=
F_Q(z_{Q+1}),
\label{eq:cftrl-convex-telescope}
\end{align}
where the last equality follows from $z_1=x_0$ and
$F_0(z_1)=\eta^{-1}R_{x_0}(x_0)=0$.

Since $z_{Q+1}$ minimizes $F_Q$, for every $u\in\X$, we have
\[
F_Q(z_{Q+1})
\le
F_Q(u)
=
\sum_{s=1}^Q\ell_s(u)
+\frac1{2\eta}d^2(x_0,u)
\le
\sum_{s=1}^Q\ell_s(u)
+\frac{D^2}{2\eta}.
\]
Combining this inequality with Equation~\eqref{eq:cftrl-convex-telescope} and rearranging give
\begin{equation}
\sum_{s=1}^Q
\bigl(\ell_s(z_{s+1})-\ell_s(u)\bigr)
+\frac1{2\eta}\sum_{s=1}^Q d^2(z_s,z_{s+1})
\le
\frac{D^2}{2\eta}.
\label{eq:cftrl-convex-be-leader}
\end{equation}

Using Equation~\eqref{eq:cftrl-convex-be-leader}, one can derive
\begin{align}
\sum_{s=1}^Q\bigl(\ell_s(z_s)-\ell_s(u)\bigr)
&=
\sum_{s=1}^Q
\bigl(\ell_s(z_{s+1})-\ell_s(u)\bigr)
+
\sum_{s=1}^Q
\bigl(\ell_s(z_s)-\ell_s(z_{s+1})\bigr)
\notag\\
&\le
\sum_{s=1}^Q
\bigl(\ell_s(z_{s+1})-\ell_s(u)\bigr)
+
BL\sum_{s=1}^Q d(z_s,z_{s+1})
\notag\\
&\le
\frac{D^2}{2\eta}
+
\sum_{s=1}^Q
\left(
BLd(z_s,z_{s+1})
-\frac{d^2(z_s,z_{s+1})}{2\eta}
\right),
\label{eq:cftrl-convex-pre-undelayed}
\end{align}
where the first inequality utilizes the $BL$-Lipschitz continuity of $\ell_s$

For every $r\ge0$,
\[
BLr-\frac{r^2}{2\eta}
=
\frac{\eta B^2L^2}{2}
-\frac{(r-\eta BL)^2}{2\eta}
\le
\frac{\eta B^2L^2}{2}.
\]
Applying this inequality to every summand in Equation~\eqref{eq:cftrl-convex-pre-undelayed} yields
\begin{equation}
\sum_{s=1}^Q\bigl(\ell_s(z_s)-\ell_s(u)\bigr)
\le
\frac{D^2}{2\eta}
+\frac{\eta}{2}QB^2L^2.
\label{eq:cftrl-convex-undelayed}
\end{equation}

It remains to control the one-block delay. Since $z_{s+1}$ minimizes $F_s=F_{s-1}+\ell_s$,
\[
F_{s-1}(z_{s+1})+\ell_s(z_{s+1})
\le
F_{s-1}(z_s)+\ell_s(z_s).
\]
Rearranging this inequality and using the Lipschitz continuity of $\ell_s$ give
\[
F_{s-1}(z_{s+1})-F_{s-1}(z_s)
\le
\ell_s(z_s)-\ell_s(z_{s+1})
\le
BLd(z_s,z_{s+1}).
\]
On the other hand, the $\eta^{-1}$-strong geodesic convexity of $F_{s-1}$ and the optimality of $z_s$ imply
\[
F_{s-1}(z_{s+1})-F_{s-1}(z_s)
\ge
\frac1{2\eta}d^2(z_s,z_{s+1}).
\]
Combining the preceding two inequalities gives
\[
\frac1{2\eta}d^2(z_s,z_{s+1})
\le
BLd(z_s,z_{s+1}).
\]
If $z_s=z_{s+1}$, the following bound holds trivially. Otherwise, dividing by $d(z_s,z_{s+1})$ yields
\begin{equation}
d(z_s,z_{s+1})
\le
2\eta BL.
\label{eq:cftrl-convex-leader-move}
\end{equation}

Since $\hat x_1=z_1$ and $\hat x_s=z_{s-1}$ for $s\ge2$, Lipschitz continuity gives
\[
\ell_1(\bar x_1)=\ell_1(z_1),
\qquad
\ell_s(\hat x_s)
\le
\ell_s(z_s)+BLd(z_{s-1},z_s),
\quad s=2,\ldots,Q.
\]
Equation~\eqref{eq:cftrl-convex-leader-move} therefore implies
\begin{equation}
BL\sum_{s=2}^Q d(z_{s-1},z_s)
\le
2\eta(Q-1)B^2L^2
\le
2\eta QB^2L^2.
\label{eq:cftrl-convex-delay-penalty}
\end{equation}
Combining Equations~\eqref{eq:cftrl-convex-undelayed} and
\eqref{eq:cftrl-convex-delay-penalty}, we obtain
\begin{align*}
\sum_{s=1}^Q\bigl(\ell_s(\hat x_s)-\ell_s(u)\bigr)
&\le
\sum_{s=1}^Q\bigl(\ell_s(z_s)-\ell_s(u)\bigr)
+BL\sum_{s=2}^Q d(z_{s-1},z_s)\\
&\le
\frac{D^2}{2\eta}
+\left(\frac12+2\right)\eta QB^2L^2\\
&=
\frac{D^2}{2\eta}
+\frac{5\eta}{2}QB^2L^2,
\end{align*}
which proves the statement of Lemma~\ref{lem:cftrl-convex-central}.
\end{proof}

Combining the decision stability established in Lemma~\ref{lem:cftrl-decision-error} with the centralized delayed-FTRL guarantee in Lemma~\ref{lem:cftrl-convex-central} gives the regret guarantee of ADM-FTRL for geodesically convex losses.
The resulting bound achieves improved network dependence through accelerated gossip over function states while remaining independent of the curvature-dependent factor. We now restate Theorem~\ref{thm:admi-ftrl-convex} and provide its proof.

\thmftrlconvex*
\begin{proof}
Fix an agent $i\in V$ and a comparator $u\in\X$. By Assumptions~\ref{assum:convex-loss} and~\ref{assum:lipschitz}, every block loss $\ell_s$ is geodesically convex and $BL$-Lipschitz. Indeed, for every $x,y\in\X$,
\[
|\ell_s(x)-\ell_s(y)|
\le
\frac1N\sum_{j=1}^N\sum_{t\in\mathcal I_s}
|f_{t,j}(x)-f_{t,j}(y)|
\le
BLd(x,y).
\]
Since $\bar H_s$ is a sum of geodesically convex block losses, it is geodesically convex. Hence, the central objective $\bar H_s+\frac1\eta R_{x_0}$ is $\eta^{-1}$-strongly geodesically convex. Applying Lemma~\ref{lem:cftrl-decision-error} with $m=\eta^{-1}$ gives
\begin{equation}
d(y_{s,i},\hat x_s)
\le
\frac43\eta BL,
\qquad s\in[Q].
\label{eq:cftrl-convex-decision-distance}
\end{equation}

Lemma~\ref{lem:cftrl-convex-central} gives
\begin{equation}
\sum_{s=1}^Q\bigl(\ell_s(\hat x_s)-\ell_s(u)\bigr)
\le
\frac{D^2}{2\eta}
+\frac{5\eta}{2}QB^2L^2.
\label{eq:cftrl-convex-central-applied}
\end{equation}
For every block $s$, the $BL$-Lipschitz continuity of $\ell_s$ and
Equation~\eqref{eq:cftrl-convex-decision-distance} imply
\[
\ell_s(y_{s,i})-\ell_s(\hat x_s)
\le
BLd(y_{s,i},\hat x_s)
\le
\frac43\eta B^2L^2.
\]
Summing this inequality over $s=1,\ldots,Q$ and applying
Equation~\eqref{eq:cftrl-convex-central-applied} yield
\begin{align}
\sum_{s=1}^Q\bigl(\ell_s(y_{s,i})-\ell_s(u)\bigr)
&=
\sum_{s=1}^Q\bigl(\ell_s(y_{s,i})-\ell_s(\hat x_s)\bigr)
+\sum_{s=1}^Q\bigl(\ell_s(\hat x_s)-\ell_s(u)\bigr)\notag\\
&\le
\frac43\eta QB^2L^2
+\frac{D^2}{2\eta}
+\frac{5\eta}{2}QB^2L^2\notag\\
&=
\frac{D^2}{2\eta}
+\frac{23\eta}{6}QB^2L^2.
\label{eq:cftrl-convex-node}
\end{align}

For every $t\in\mathcal I_s$, Algorithm~\ref{alg:acftrl} plays
$x_{t,i}=y_{s,i}$. Consequently, the definitions of $f_t$ and $\ell_s$ give
\begin{align}
    \sum_{t=1}^T\bigl(f_t(x_{t,i})-f_t(u)\bigr)
=&
N\sum_{s=1}^Q
\bigl(\ell_s(y_{s,i})-\ell_s(u)\bigr)\notag\\
\le&
N\left(
\frac{D^2}{2\eta}
+\frac{23\eta}{6}QB^2L^2
\right),
\label{eq:cftrl-convex-individual}
\end{align}
where the last inequality uses Equation~\eqref{eq:cftrl-convex-node}.

Substituting $\eta=\frac{D}{L\sqrt{B(T+B)}}$ into Equation~\eqref{eq:cftrl-convex-individual} yields
\begin{align}
\sum_{t=1}^T\bigl(f_t(x_{t,i})-f_t(u)\bigr)
&\le
\frac{NDL}{2}\sqrt{B(T+B)}
+\frac{23}{6}\frac{NDB^2LQ}{\sqrt{B(T+B)}}\notag\\
&\le
\left(\frac12+\frac{23}{6}\right)
NDL\sqrt{B(T+B)}\notag\\
&=
\frac{13}{3}NDL\sqrt{B(T+B)},\label{eq:cftrl-convex-explicit}
\end{align}
where the second inequality uses $BQ=T\le T+B$.

Since \(Q=T/B\geq1\), we have \(B\leq T\), and hence
\(T+B\leq2T\). Substituting Equation~\eqref{eq:block-length} into Equation~\eqref{eq:cftrl-convex-explicit} yields 
\begin{align*}
    \sum_{t=1}^T\bigl(f_t(x_{t,i})-f_t(u)\bigr)=\O (DLN\rho^{-1/4}\sqrt{T\log N}).
\end{align*}

Setting \(u=u^\star\) and taking the maximum over \(i\in V\) according to the definition of \(\Reg_T\) completes the proof.
\end{proof}

\subsection{Omitted proof details for Theorem~\ref{thm:admi-ftrl-strong}}
For strongly geodesically convex losses, the centralized FTRL analysis can further exploit the increasing curvature of the accumulated loss function. The following lemma establishes the corresponding delayed-FTRL regret bound for the centralized sequence.
\begin{restatable}[Strongly convex central delayed-FTRL regret]{lemma}{lemcentralftrlstrong}
\label{lem:cftrl-strong-central}
Suppose that $\ell_1,\ldots,\ell_Q$ are $B\mu$-strongly geodesically convex and $BL$-Lipschitz on $\X$. Define $\hat x_s\triangleq\argmin_{x\in\X}\left\{\bar H_s(x)+B\mu R_{x_0}(x)\right\}, s\in[Q].$ Then, for every $u\in\X$,
\begin{equation}
\sum_{s=1}^{Q}\bigl(\ell_s(\hat x_s)-\ell_s(u)\bigr)
\le
\frac{B\mu D^2}{2}
+\frac{4BL^2}{\mu}(1+\log Q).
\label{eq:cftrl-strong-central-regret}
\end{equation}
\end{restatable}

\begin{proof}
Define the centralized FTRL decisions
\[
z_s
\triangleq
\argmin_{x\in\X}
\left\{
\sum_{\tau=1}^{s-1}\ell_\tau(x)
+B\mu R_{x_0}(x)
\right\},
\qquad s=1,\ldots,Q+1.
\]
Since the sum is empty for $s=1$, we have $z_1=x_0$. Moreover,
Equation~\eqref{eq:cftrl-central-history} gives
\[
\hat x_1=z_1,
\qquad
\hat x_s=z_{s-1},
\quad s=2,\ldots,Q.
\]

For $s=0,\ldots,Q$, define
\[
F_s(x)
\triangleq
\sum_{\tau=1}^{s}\ell_\tau(x)
+B\mu R_{x_0}(x),
\]
where the sum is empty when $s=0$. Thus, $z_s$ minimizes $F_{s-1}$ and
$z_{s+1}$ minimizes $F_s$. Since every $\ell_\tau$ is
$B\mu$-strongly geodesically convex and $R_{x_0}$ is $1$-strongly
geodesically convex, $F_{s-1}$ is $sB\mu$-strongly geodesically convex.

From the optimality of $z_{s+1}$ for $F_s=F_{s-1}+\ell_s$, we have
\[
F_{s-1}(z_{s+1})+\ell_s(z_{s+1})
\le
F_{s-1}(z_s)+\ell_s(z_s).
\]
Rearranging the above inequality and applying the $BL$-Lipschitz continuity
of $\ell_s$ yield
\begin{equation}
    F_{s-1}(z_{s+1})-F_{s-1}(z_s)\le\ell_s(z_s)-\ell_s(z_{s+1})\le BLd(z_s,z_{s+1}).\label{eq_Fupper}
\end{equation}
On the other hand, the $sB\mu$-strong geodesic convexity of
$F_{s-1}$ and the optimality of $z_s$ imply
\begin{equation}
    F_{s-1}(z_{s+1})-F_{s-1}(z_s)\ge
\frac{sB\mu}{2}d^2(z_s,z_{s+1}).\label{eq_Flower}
\end{equation}
Combining Equation~\eqref{eq_Fupper} with Equation~\eqref{eq_Flower}, it follows that
\[
\frac{sB\mu}{2}d^2(z_s,z_{s+1})
\le
BLd(z_s,z_{s+1}).
\]
If $z_s=z_{s+1}$, the following bound holds trivially. Otherwise, for $s\in[Q]$, dividing by $\frac{sB\mu}{2}d(z_s,z_{s+1})$ yields
\begin{equation}
d(z_s,z_{s+1})
\le
\frac{2L}{s\mu}.
\label{eq:cftrl-strong-leader-move}
\end{equation}

Since $z_s$ minimizes $F_{s-1}$, $F_{s-1}(z_{s+1})\ge F_{s-1}(z_s).$ Using this inequality together with $\ell_s(z_{s+1})=F_s(z_{s+1})-F_{s-1}(z_{s+1})$, one can derive $\ell_s(z_{s+1})\le F_s(z_{s+1})-F_{s-1}(z_s).$ Summing over $s=1,\ldots,Q$ telescopes the right-hand side:
\begin{align}
\sum_{s=1}^{Q}\ell_s(z_{s+1})
&\le
\sum_{s=1}^{Q}
\bigl(F_s(z_{s+1})-F_{s-1}(z_s)\bigr)\notag\\
&=
F_{Q}(z_{Q+1})-F_0(z_1)
=
F_{Q}(z_{Q+1}),\label{eq_lszs}
\end{align}
where the last equality follows from $z_1=x_0$ and
$F_0(z_1)=B\mu R_{x_0}(x_0)=0$. 

Since $z_{Q+1}$ minimizes $F_{Q}$,
comparison with any $u\in\X$ gives
\begin{equation}
F_{Q}(z_{Q+1})\le F_{Q}(u)
=\sum_{s=1}^{Q}\ell_s(u)+B\mu R_{x_0}(u)
\le \sum_{s=1}^{Q}\ell_s(u)+\frac{B\mu D^2}{2}.\label{eq_Fszs}
\end{equation}
The following relation holds as a consequence of Equation~\eqref{eq_lszs} and Equation~\eqref{eq_Fszs}.
\begin{equation}
\sum_{s=1}^{Q}
\bigl(\ell_s(z_{s+1})-\ell_s(u)\bigr)
\le
\frac{B\mu D^2}{2}.
\label{eq:cftrl-strong-be-leader}
\end{equation}

Applying Equation~\eqref{eq:cftrl-strong-be-leader} and Assumption~\ref{assum:lipschitz}, one can obtain
\begin{align}
\sum_{s=1}^{Q}\bigl(\ell_s(z_s)-\ell_s(u)\bigr)
&=\sum_{s=1}^{Q}\bigl(\ell_s(z_s)-\ell_s(z_{s+1})+\ell_s(z_{s+1})-\ell_s(u)\bigr)\notag\\
&\le
\frac{B\mu D^2}{2}
+BL\sum_{s=1}^{Q}d(z_s,z_{s+1})\notag\\
&\le
\frac{B\mu D^2}{2}
+\frac{2BL^2}{\mu}\sum_{s=1}^{Q}\frac1s\notag\\
&\le
\frac{B\mu D^2}{2}
+\frac{2BL^2}{\mu}(1+\log Q),
\label{eq:cftrl-strong-undelayed}
\end{align}
where the second inequality is obtained by substituting Equation~\eqref{eq:cftrl-strong-leader-move}.

It remains to account for the one-block delay. Since
$\hat x_1=z_1$ and $\hat x_s=z_{s-1}$ for $s\ge2$, Lipschitz continuity
implies
\[
\ell_1(\hat x_1)=\ell_1(z_1),
\qquad
\ell_s(\hat x_s)
\le
\ell_s(z_s)+BLd(z_{s-1},z_s),
\quad s=2,\ldots,Q.
\]
Applying Equation~\eqref{eq:cftrl-strong-leader-move} with index $s-1$
gives
\begin{align}
BL\sum_{s=2}^{Q}d(z_{s-1},z_s)
&\le
\frac{2BL^2}{\mu}
\sum_{s=2}^{Q}\frac1{s-1}\notag\\
&\le
\frac{2BL^2}{\mu}(1+\log Q).
\label{eq:cftrl-strong-delay-penalty}
\end{align}
Combining Equations~\eqref{eq:cftrl-strong-undelayed} and
\eqref{eq:cftrl-strong-delay-penalty} yields
\begin{align*}
\sum_{s=1}^{Q}\bigl(\ell_s(\hat x_s)-\ell_s(u)\bigr)
&\le
\sum_{s=1}^{Q}\bigl(\ell_s(z_s)-\ell_s(u)\bigr)
+BL\sum_{s=2}^{Q}d(z_{s-1},z_s)\\
&\le
\frac{B\mu D^2}{2}
+\frac{4BL^2}{\mu}(1+\log Q),
\end{align*}
which proves Equation~\eqref{eq:cftrl-strong-central-regret}.
\end{proof}

For the sake of completeness, we restate Theorem~\ref{thm:admi-ftrl-strong} and provide its proof below.

\thmftrlstrong*
\begin{proof}
Fix an agent $i\in V$ and a comparator $u\in\X$. Since $T$ is divisible by $B$, every block contains $B$ original loss functions. Therefore,
Assumptions~\ref{assum:lipschitz} and~\ref{assum:strong-loss} imply that
$\ell_s$ is $B\mu$-strongly geodesically convex and $BL$-Lipschitz for
$s=1,\ldots,Q$.

Since \(\eta=(B\mu)^{-1}\), the central objective in block \(s\) is
\(\bar H_s+B\mu R_{x_0}\). For \(s\geq3\),
Equation~\eqref{eq:cftrl-central-history} expresses \(\bar H_s\) as
the sum of \(s-2\) block losses, and hence \(\bar H_s\) is
\((s-2)B\mu\)-strongly geodesically convex. Moreover,
Lemma~\ref{lem:sup-cat0} implies that \(R_{x_0}\) is
\(1\)-strongly geodesically convex. Therefore, the central objective
\(\bar H_s+B\mu R_{x_0}\) is
\((s-1)B\mu\)-strongly geodesically convex. The initialization gives
$y_{s,i}=\hat x_s=x_0$ for $s=1,2$. For $s=3,\ldots,Q$, applying
Lemma~\ref{lem:cftrl-decision-error} with $m=(s-1)B\mu$ yields
\begin{equation}
d(y_{s,i},\hat x_s)
\le
\frac{4BL}{3(s-1)B\mu}
=
\frac{4L}{3(s-1)\mu}.
\label{eq:cftrl-strong-decision-distance}
\end{equation}

Lemma~\ref{lem:cftrl-strong-central} gives
\begin{equation}
\sum_{s=1}^{Q}\bigl(\ell_s(\hat x_s)-\ell_s(u)\bigr)
\le
\frac{B\mu D^2}{2}
+\frac{4BL^2}{\mu}(1+\log Q).
\label{eq:cftrl-strong-central-applied}
\end{equation}
Since $\ell_s$ is $BL$-Lipschitz and $y_{s,i}=\hat x_s$ for $s=1,2$,
Equation~\eqref{eq:cftrl-strong-decision-distance} implies
\begin{align}
\sum_{s=1}^{Q}
\bigl(\ell_s(y_{s,i})-\ell_s(\hat x_s)\bigr)
&\le
BL\sum_{s=3}^{Q}d(y_{s,i},\hat x_s)\notag\\
&\le
\frac{4BL^2}{3\mu}
\sum_{s=3}^{Q}\frac1{s-1}\notag\\
&\le
\frac{4BL^2}{3\mu}(1+\log Q).
\label{eq:cftrl-strong-local-central}
\end{align}
Combining Equations~\eqref{eq:cftrl-strong-central-applied} and
\eqref{eq:cftrl-strong-local-central} yields
\begin{align}
    \sum_{s=1}^{Q}\bigl(\ell_s(y_{s,i})-\ell_s(u)\bigr)
&=\sum_{s=1}^{Q}
\bigl(\ell_s(y_{s,i})-\ell_s(\hat x_s)\bigr)+\sum_{s=1}^{Q}\bigl(\ell_s(\hat x_s)-\ell_s(u)\bigr)\notag\\
&\le
\frac{B\mu D^2}{2}
+\frac{16BL^2}{3\mu}(1+\log Q).
\label{eq:cftrl-strong-block-regret}
\end{align}

As in the convex case, the definitions of $f_t$ and $\ell_s$, together
with $x_{t,i}=y_{s,i}$ for every $t\in\mathcal I_s$, give
\begin{align}
    \sum_{t=1}^T\bigl(f_t(x_{t,i})-f_t(u)\bigr)
&=
N\sum_{s=1}^Q\bigl(\ell_s(y_{s,i})-\ell_s(u)\bigr)\notag\\
&\le
NB\left[
\frac{\mu D^2}{2}
+\frac{16L^2}{3\mu}(1+\log Q)
\right],
\label{eq:cftrl-strong-individual}
\end{align}
where the last inequality employs Equation~\eqref{eq:cftrl-strong-block-regret}.

It remains to remove the diameter dependence from this bound.As established in Equation~\eqref{eq:strong-lipschitz-diameter},
Assumptions~\ref{assum:lipschitz} and~\ref{assum:strong-loss} imply
\[D\leq\frac{4L}{\mu}.\]

Consequently, $\frac{\mu D^2}{2}\le\frac{8L^2}{\mu}$ holds.
Substituting this bound into Equation~\eqref{eq:cftrl-strong-individual}
gives
\[
\sum_{t=1}^T\bigl(f_t(x_{t,i})-f_t(u)\bigr)
=O\left(\frac{NBL^2}{\mu}(1+\log Q)\right).
\]
For \(T\geq2\), since \(Q=T/B\leq T\), we have
\[
1+\log Q
\leq
1+\log T
=
\mathcal{O}(\log T).
\]
Moreover, Equation~\eqref{eq:block-length} gives
\[
B=\mathcal{O}\left(\rho^{-1/2}\log N\right).
\]
Therefore, we have
\[
\sum_{t=1}^T
\bigl(f_t(x_{t,i})-f_t(u)\bigr)
=
\mathcal{O}\left(
\frac{L^2}{\mu}
N\rho^{-1/2}\log N\log T
\right).
\]
Setting \(u=u^\star\) and taking the maximum over \(i\in V\) according to the definition of \(\Reg_T\) completes the proof.
\end{proof}

\end{document}